\documentclass[]{innovator}
\usepackage{enumitem}
\usepackage{needspace}
\usepackage{pifont}
\usepackage[toc,page,header]{appendix}
\usepackage[utf8]{inputenc}
\usepackage[T1]{fontenc}
\usepackage{hyperref}
\usepackage{url}
\usepackage{xurl} 
\usepackage{graphicx}
\usepackage{booktabs}
\usepackage{amsfonts}
\usepackage{nicefrac}
\usepackage{makecell}
\usepackage{microtype}
\usepackage{amsmath}
\usepackage{etoolbox}
\usepackage{minitoc}
\usepackage{tablefootnote}
\usepackage{threeparttable}
\usepackage{wrapfig}
\usepackage{fontawesome5}
\usepackage{float}
\usepackage{multirow}
\usepackage{ulem}
\useunder{\uline}{\ul}{}
\usepackage{colortbl}
\usepackage{longtable}
\usepackage{color}
\usepackage{CJKutf8}
\definecolor{sectionblue}{RGB}{230,242,255}
\tcbuselibrary{skins,breakable}

\definecolor{EvalPromptBlue}{HTML}{4F8DF7}

\newtcolorbox{EvalPrompt}[2][]{
  enhanced,
  breakable,
  title={#2},
  title after break={#2\space (continued)},
  colframe=EvalPromptBlue,
  colback=white,
  colbacktitle=EvalPromptBlue,
  coltitle=white,
  fonttitle=\bfseries,
  fontupper=\small,
  boxrule=0.8pt,
  arc=2pt,
  left=8pt,
  right=8pt,
  top=6pt,
  bottom=6pt,
  before skip=8pt,
  after skip=6pt,
  before upper={
    \raggedright
    \setlength{\parindent}{0pt}
    \setlength{\parskip}{0pt}
    \emergencystretch=2em
  },
  #1
}

\makeatletter
\DeclareRobustCommand{\selectfont}{%
  \ifx\f@linespread\baselinestretch\else
    \set@fontsize\baselinestretch\f@size\f@baselineskip\fi
  \ifx\delayed@f@adjustment\@empty\else
    \let\f@shape@saved\f@shape
    \let\f@series@saved\f@series
    \delayed@f@adjustment
    \maybe@load@fontshape
    \ifcsname \f@encoding/\f@family/\f@series/\f@shape\endcsname\else
      \let\f@shape\f@shape@saved
      \let\f@series\f@series@saved
      \let\delayed@merge@font@shape\merge@font@shape
      \let\delayed@merge@font@series\merge@font@series
      \delayed@f@adjustment
      \let\delayed@merge@font@shape\merge@font@shape@without@substitution
      \let\delayed@merge@font@series\merge@font@series@without@substitution
    \fi
    \let\delayed@f@adjustment\@empty
  \fi
  \@forced@seriesfalse
  \xdef\font@name{\csname\curr@fontshape/\f@size\endcsname}%
  \pickup@font
  \font@name
  \expandafter\ifx\csname CJK@\curr@fontshape\endcsname\relax\else
    \CJK@bold@false\csname CJK@\curr@fontshape\endcsname
  \fi
\UseHook{selectfont}\size@update\enc@update
}
\makeatother

\usepackage{adjustbox}
\usepackage{eso-pic}

\title{InnovatorVL-v2: A Multimodal Large Language Model for Scientific Discovery and Industry}

\def\huggingface{\raisebox{-1.5pt}{\includegraphics[height=1.05em]{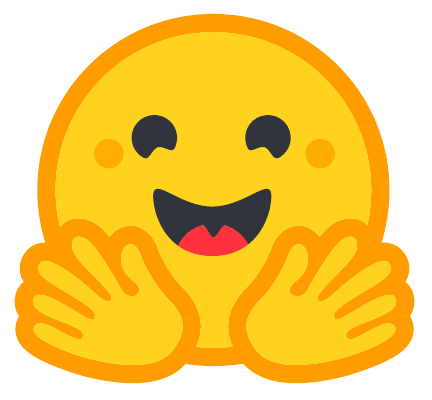}}}
\def\github{\raisebox{-1.5pt}{\includegraphics[height=1.1em]{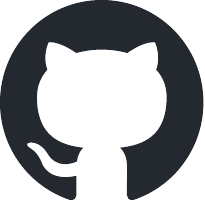}}}

\newcommand{\authorfnmark}{}
\protected\def\authorfn#1{\gappto\authorfnmark{\protect\footnotemark[#1]}}
\DeclareRobustCommand{\authorformat}[2][]{%
  \authorfont {\normalfont\bfseries \gdef\authorfnmark{}#2$^{#1}$\authorfnmark}%
}

\author[1]{Tianle Niu}
\author[1]{Junjie Chen}
\author[1, 2]{Yuhang Han}
\author[1]{Qinming Zhou}
\author[1]{Delin Mao}
\author[1]{Haocong He}
\author[2]{\\Xi Fang}
\author[1]{Qingyan Wei}
\author[1]{Duo Xu}
\author[1]{Kang An}
\author[1]{Chenxu Du}
\author[1]{\\Siheng Chen}
\author[1]{Qibing Ren}
\author[1]{Weinan E}
\author[2]{Linfeng Zhang}
\author[1]{Linfeng Zhang\authorfn{2}}

\affiliation[1]{School of Artificial Intelligence, Shanghai Jiao Tong University}
\affiliation[2]{DP Technology}

\abstract{
We introduce \textbf{InnovatorVL-v2}, a dense 9B-parameter multimodal
model built on Qwen3.5-9B-Base that strengthens both general and scientific
understanding through a training pipeline centred on systematic curation of
public multimodal corpora.
The training pipeline combines data selection, instruction synthesis, mixture optimisation, and token-level credit assignment.
Recursive self-improvement guides data scoring and retention-range search
for continued pre-training. For supervised fine-tuning, failure-guided synthesis
creates evidence-grounded instructions for problem types identified from
development-set errors. Accepted synthetic examples are combined with original
instructions before joint selection using the same curation procedure.
Rank-based mixture optimisation then adapts MergeMix's model-merging proxy
to select proportions for the retained data using within-benchmark ranks.
For reinforcement learning, we introduce Visual Evidence-Calibrated
Reinforcement Learning (VEC-RL), which applies Outcome-Conditioned Visual
Credit (OVC) to redistribute sequence-level advantages across tokens.
Across 22 benchmarks, InnovatorVL-v2 achieves average scores of 80.18,
59.71, and 61.56 in general, scientific, and spatial understanding,
respectively, leading all compared baselines in every category.
Relative to Qwen3.5-9B, InnovatorVL-v2 improves
general and scientific averages by 3.32 and 17.70 points, respectively,
and outperforms it on 21 of the 22 benchmarks.

\vspace{1em}
\small \faGlobe~\textbf{Homepage}:
\href{https://turturturturtur.github.io/innovatorVLv2/}{https://turturturturtur.github.io/innovatorVLv2/} \\
\small \github~\textbf{GitHub}: \href{https://github.com/turturturturtur/InnovatorVL-v2-eval-harness}{https://github.com/turturturturtur/InnovatorVL-v2-eval-harness} \\
\small \huggingface~\textbf{Model}: \href{https://huggingface.co/InnovatorLab/InnovatorVL-v2}{https://huggingface.co/InnovatorLab/InnovatorVL-v2}
\vspace{-3em}
}

\begin{document}

\maketitle

{
\footnotetext[2]{Corresponding authors.}
}

\newpage
\begin{spacing}{1.2}
\begingroup
\hypersetup{linkcolor=black}
\renewcommand{\cftsecfont}{\normalfont\color{black}}
\renewcommand{\cftsecpagefont}{\normalfont\color{black}}
\renewcommand{\cfttoctitlefont}{\normalfont\bfseries\sectionfont\color{black}}
\tableofcontents
\endgroup
\end{spacing}

\newpage
\section{Introduction}
\label{sec:introduction}

Multimodal large language models have expanded the scope of
language-based interaction to include visual perception, document
understanding, and reasoning over images.
Recent models such as Qwen3.8-Max~\citep{qwenteam2026qwen38} and
Kimi K3~\citep{team2026kimik3} demonstrate broad capabilities
across diverse multimodal tasks.
Extending these capabilities to scientific applications requires models
to interpret information-rich visual evidence, connect it with
domain-specific knowledge, and recover precise structures and relations.
Scientific benchmarks such as Scientists' First Exam
(SFE; \citealp{zhou2025sfe}) expose persistent challenges in scientific
perception, understanding, and reasoning.
Recent work on Innovator-VL~\citep{wen2026innovator} further motivates
developing scientific multimodal capabilities alongside general visual
competence.

A central challenge is how to organise training data and learning
signals to develop these capabilities together.
General visual corpora, scientific images, and instruction datasets
differ in quality, coverage, and learning objectives.
Combining them requires decisions about which examples to retain, how
much training to allocate to each source, and which missing examples
to generate.
These decisions become particularly difficult when model quality is
measured across heterogeneous tasks.
Methods such as RegMix~\citep{liu2024regmix} and
Olmix~\citep{chen2026olmix} target data mixing for text-only language
models and do not directly handle the heterogeneous score scales and task
trade-offs in multimodal post-training.
We also observe that selecting mixtures through aggregated benchmark
scores can favour tasks with large score variations, directing the
search towards gains on a few benchmarks at the expense of broader
performance.
Beyond data selection, reinforcement learning introduces a complementary
challenge in credit assignment.
A response-level outcome indicates overall success, but provides
limited information about the contribution of individual visual
observations and reasoning steps.
A correct visual observation, for example, may precede a reasoning
error that leads to an incorrect final answer.

In this report, we introduce \textbf{InnovatorVL-v2}, a multimodal large
language model initialised from
\textbf{Qwen3.5-9B-Base}~\citep{qwenteam2026qwen35}, designed to strengthen
scientific understanding while maintaining broad general and spatial
capabilities.
Our training pipeline is organised into two stages:
\textbf{pre-training} and \textbf{post-training}.
Pre-training applies recursive data governance to construct the corpus
for continued pre-training (CPT); the same procedure is reused to curate the post-training instruction pool (Section~\ref{sec:data_curation}).
Post-training comprises supervised fine-tuning (SFT) followed by
reinforcement learning (RL), supported by three components:
failure-guided data synthesis, rank-based data mixture optimisation,
and Visual Evidence-Calibrated Reinforcement Learning (VEC-RL).

\begin{figure*}[!t]
    \centering
    \includegraphics[width=\textwidth]{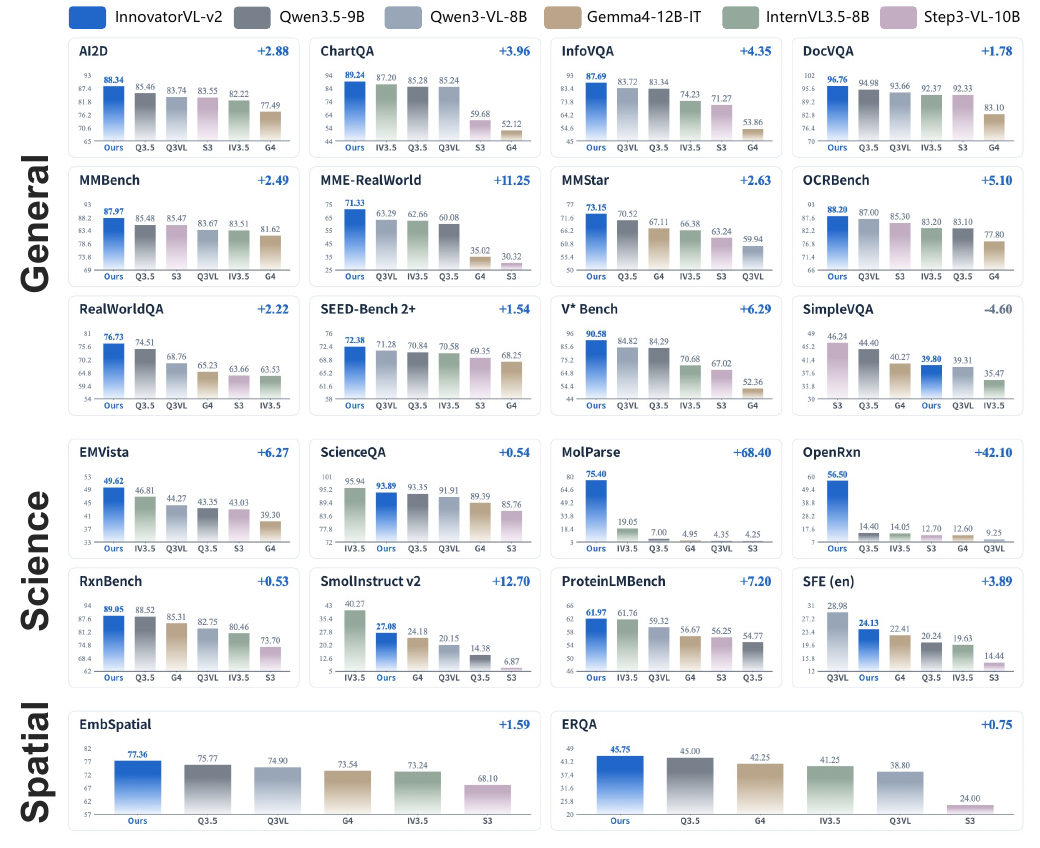}
        \caption{\textbf{Performance overview across 22 benchmarks.} Each panel
compares InnovatorVL-v2 against five post-trained baselines
(Table~\ref{tab:evaluation_detailed} also includes Qwen3.5-9B-Base).
Bars are sorted within each panel, and the value in the upper-right corner
shows the score-point difference relative to Qwen3.5-9B. Higher scores are
better; full evaluation details appear in Section~\ref{sec:evaluation}.}
    \label{fig:benchmark_overview}
\end{figure*}

Figure~\ref{fig:benchmark_overview} provides an overview of the model's
performance across general multimodal, scientific, and spatial tasks.

During \textbf{pre-training}, we curate publicly available multimodal corpora
using a recursive self-improvement (RSI) approach to data governance. Inspired
by the composable processing operators and evaluation feedback in
Data-Juicer~\citep{chen2023datajuicer}, we cache multimodal quality scores and
use downstream evaluation feedback to refine the filtering recipe. We use the retained corpus for CPT before supervised adaptation and reinforcement learning.

\textbf{Post-training} then develops the model's task capabilities through three
complementary components. First, failure-guided synthesis extends the original instruction collection.
Development-set errors identify the problem types targeted by the four-stage
pipeline in Section~\ref{sec:data_synthesis}. Accepted synthetic examples are
combined with original instructions before joint data selection.

Second, rank-based mixture optimisation determines the sampling proportions
of the retained SFT sources. Building on
MergeMix~\citep{wang2026mergemix}, we use model merging as a proxy for
evaluating mixture choices. We sample candidate coefficients from a Dirichlet
distribution, evaluate the corresponding merged models, and learn a surrogate
from their rankings across benchmarks. The selected coefficients determine the
proportions of post-training data drawn from each source. Using within-benchmark
rankings reduces dependence on absolute score scales and offsets, preventing a
benchmark from dominating the objective solely through the numerical magnitude
of its scores.

Finally, we adopt Outcome-Conditioned Visual Credit (OVC)~\citep{OVC}
for token-level credit assignment under verifiable outcome supervision.
We refer to this application as \textbf{VEC-RL}. Using intermediate hidden states, it
measures each token's image affinity relative to its non-image prompt context
and combines this signal with prediction-aware features. Credit is calibrated
through feature contrasts between responses with positive and negative
group-relative advantages. The resulting positive, normalised token weights
preserve advantage signs while redistributing update strength across and within
responses. Used with GSPO-token~\citep{zheng2025group}, this calibration retains
sequence-level clipping and reuses existing rollouts, requiring neither an
auxiliary process reward model nor additional inference-time components.

Across the 22 benchmarks in Table~\ref{tab:evaluation_detailed}, InnovatorVL-v2
ranks first on \textbf{17 benchmarks} (including a tie on ERQA) and leads
\textbf{11 of the 12 general benchmarks}.
Compared with Qwen3.5-9B, it improves on \textbf{21 of the 22 benchmarks},
with large gains of \textbf{68.40} points on MolParse and \textbf{42.10} points
on OpenRxn alongside improvements of \textbf{11.25} points on MME-RealWorld (EN)
and \textbf{6.29} points on V$^{*}$Bench, demonstrating stronger scientific
reasoning together with general and fine-grained visual understanding.
Overall, InnovatorVL-v2 achieves category averages of \textbf{80.18},
\textbf{59.71}, and \textbf{61.56} on general, scientific, and spatial
understanding, respectively---outperforming all compared baselines in every
category and leading the strongest scientific baseline by \textbf{12.46} points.
\section{Pre-training}
\label{sec:pretrain}

\subsection{Base Model and Data Sources}
\label{sec:pretrain_data}

\begin{figure}[!t]
 \centering
 \includegraphics[width=\linewidth]{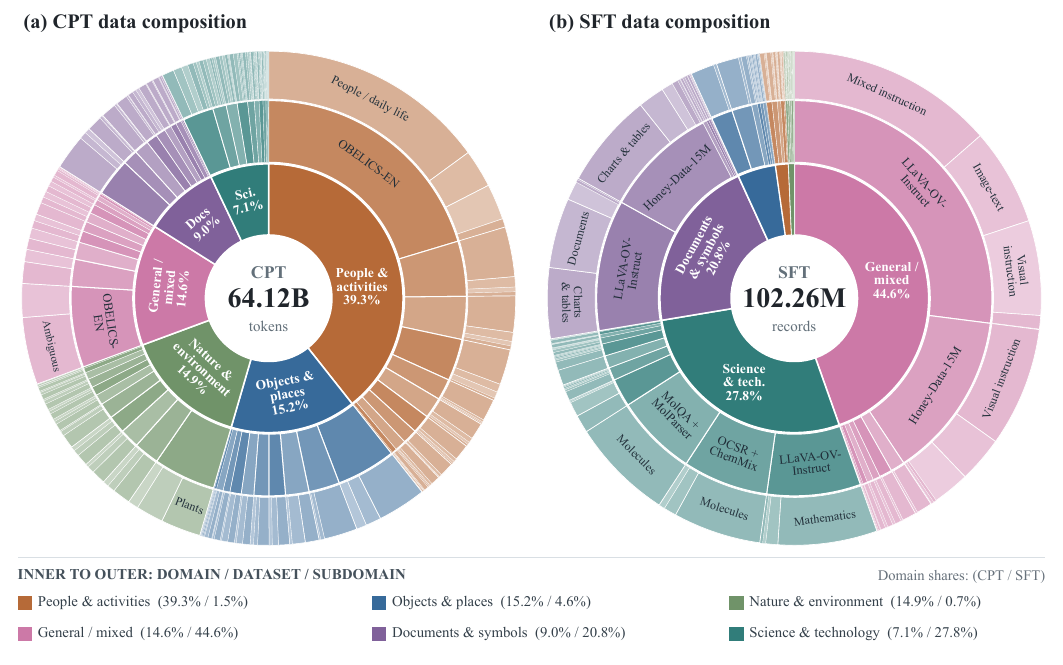}
 \caption{\textbf{Corpus composition by semantic content category.}
 \textbf{(a)} Candidate pool for continued pre-training: 64.12B tokens
 before selection, of which 43.6B are retained after the procedure in
 Section~\ref{sec:data_curation}.
 \textbf{(b)} Original SFT instruction collection: 102.26M examples.
 Accepted synthetic examples are added before joint selection, yielding a final
 SFT pool of 7M examples (Section~\ref{sec:data_synthesis}).
 Percentages are computed over the 64.12B-token CPT
 candidate pool in \textbf{(a)} and the 102.26M-example original instruction
 collection in \textbf{(b)}.}
 \label{fig:data_component}
\end{figure}

We initialise our model from
\textbf{Qwen3.5-9B-Base}~\citep{qwenteam2026qwen35} and perform
continued pre-training (CPT) on curated multimodal corpora.
The objective of this stage is to strengthen scientific understanding
while retaining broad multimodal capabilities.
The publicly available data sources described below cover interleaved
multimodal documents, web image--text pairs, and visual recognition
and segmentation data. Figure~\ref{fig:data_component} summarises the resulting corpus composition.

\paragraph{Interleaved multimodal documents.}
OBELICS~\citep{laurenccon2023obelics} contains web documents extracted from
Common Crawl, preserving images with their surrounding text within each
document. MINT-1T~\citep{awadalla2024mint1t} extends the coverage of interleaved
image--text data to HTML documents, PDFs, and arXiv papers. MINT-1T also supplies scientific document context.

\paragraph{Web image--text corpora.} COYO-700M~\citep{coyo700m} comprises images paired with English
alternative text extracted from web pages, together with metadata for data
selection. DataComp-1B~\citep{gadre2023datacomp} provides a filtered collection of web
image--text pairs from the DataComp candidate pool.
ZERO-250M~\citep{xie2023ccmb}, the pre-training corpus released with CCMB,
and Chinese-language subsets of LAION~\citep{schuhmann2022laion5b} provide
additional Chinese image--text pairs.

\paragraph{Visual recognition and segmentation sources.}
We also include images from SA-1B and ImageNet.
SA-1B, released with Segment Anything~\citep{kirillov2023segment},
is an image collection with extensive segmentation-mask annotations.
ImageNet~\citep{deng2009imagenet} contains labelled images organised
according to a semantic hierarchy of visual categories.

We retain source and intended-use metadata for the candidate pools.
Figure~\ref{fig:data_component} shows their semantic composition;
scientific material is concentrated in Science~\&~technology.
Section~\ref{sec:data_synthesis} describes the original instruction
sources and their augmentation through synthesis; the following
subsection describes joint data selection.

\subsection{Data Selection via Consensus-Driven Score-Range Optimisation}
\label{sec:data_curation}
\label{sec:pretrain_cleaning}

To curate the sources introduced above, we use a data-selection pipeline
designed for the complete multimodal training corpus. We apply a single curation
workflow to every candidate pool. A recipe
specifies joint score ranges; their intersection determines the volume and
composition retained for training and evaluation.

\begin{figure}[t]
    \centering
    \includegraphics[width=\linewidth]{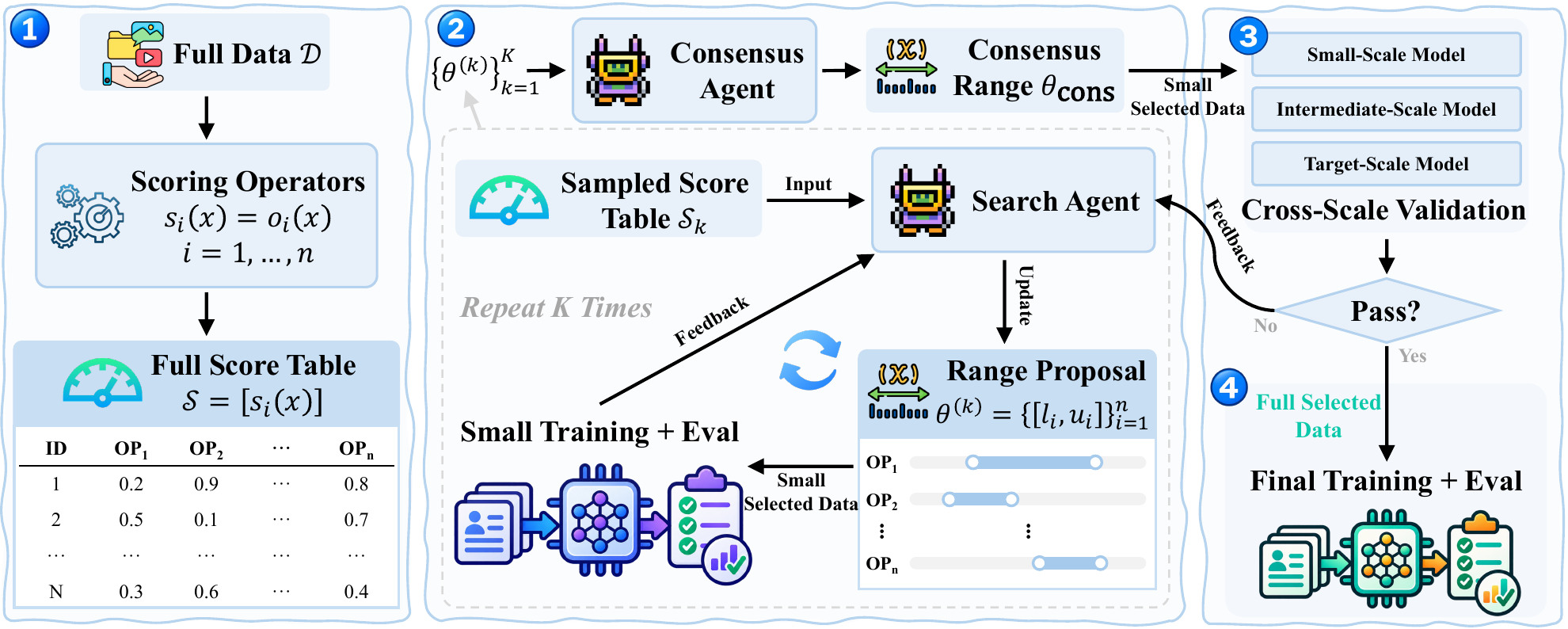}
    \caption{\textbf{Data selection via consensus-driven score-range optimisation.}
    In-house operators score all candidate data once; model-training trials guide repeated searches, and a consensus agent synthesises one joint recipe.
    Cross-scale validation tests whether the selected data remain effective from small-scale to target-scale models, returning feedback on failure or freezing the recipe on success for full-data replay, final model training, and held-out evaluation.}
    \label{fig:data_curation}
\end{figure}

Feedback-driven data--model iteration~\citep{chen2025datajuicer} and fixed-pool
recipe search~\citep{wu2026instance} motivate evaluating candidate ranges
through downstream training. Small pre-training experiments enable economical
proxy comparisons~\citep{magnusson2025datadecide}, while their sensitivity to
proxy settings calls for confirmation at the intended model
scale~\citep{wang2026can}. We therefore combine repeated agentic searches,
consensus synthesis, and cross-scale validation before replaying a fixed recipe
over all candidate data (Figure~\ref{fig:data_curation}).

\noindent\ding{182}\ \textbf{\textit{Score all candidate data.}}
We separate training and development data from held-out evaluation benchmarks prior to data selection and apply standard decontamination to the training pool.
The full candidate corpus is $\mathcal{D}=\{x_j\}_{j=1}^{N}$.
Our $n$ fixed in-house scoring operators assign multimodal quality,
difficulty, and relevance scores $s_i(x)=o_i(x)$ throughout
$\mathcal{D}$ before a candidate recipe enters downstream model-based
evaluation.

We run the operators once and cache the full score table $\mathcal{S}$,
where $\mathcal{S}_{j,i}=s_i(x_j)$.
A recipe chooses one retention interval per operator and retains a
sample only when all interval conditions jointly hold:
\begin{equation}
    \theta=\bigl([l_i,u_i]\bigr)_{i=1}^{n},
    \qquad
    A(x;\theta)=\prod_{i=1}^{n}
    \mathbf{1}\!\left[l_i\le s_i(x)\le u_i\right].
    \label{eq:data_curation_recipe}
\end{equation}
Endpoints lie on a fixed quantile grid derived from the full corpus
and shared by all sampled searches.
An operator set to its full range leaves the corresponding data
unchanged under the final joint recipe.

\noindent\ding{183}\
\textbf{\textit{Search ranges and synthesise a consensus recipe.}}
We reserve a source-stratified subset
$\mathcal{U}\subset\mathcal{D}$ for screening and draw $K$ stratified
search subsets from the remainder, with score tables
$\mathcal{S}_1,\ldots,\mathcal{S}_{K}$.
Before search, we fix the primary development metric, acceptance rules,
retained-token and source-coverage constraints, a proposal limit, and
the total compute budget for matched comparisons across all sampled
subsets.

On each subset, a search agent analyses score distributions, tested
recipes, retained-data profiles, and gains over matched random
controls.
Its accumulated history guides coordinated range updates, followed by
capacity and coverage checks before compact training trials.
Candidate and control runs start from the same checkpoint and match
retained-token volume, source sampling, optimisation settings, and
realised training tokens.
Development results guide the next proposal and select the best recipe
for that subset.

The consensus agent compares the complete recipes $\{\theta^{(k)}\}_{k=1}^{K}$
and their evaluation histories to identify joint range patterns supported across
searches. It synthesises one candidate $\theta_{\mathrm{cons}}$ on the shared
quantile grid, then checks the resulting AND intersection on the full cached
table $\mathcal{S}$. The selected pool must satisfy the preset retained-token
and source-coverage constraints before the candidate proceeds to cross-scale
validation.

\noindent\ding{184}\ \textbf{\textit{Validate data selection across model
scales.}} We apply the fixed $\theta_{\mathrm{cons}}$ to the reserved examples
in $\mathcal{U}$ and evaluate the resulting selection with small-scale, optional
intermediate-scale, and target-scale models. With all intervals held fixed, each scale compares the candidate selection against a matched random control under identical initialisation, optimisation settings, and token budgets. A recipe is accepted only if it outperforms the random control consistently across scales and random seeds without degrading protected general metrics.
A missing consensus pattern, an infeasible selected pool, or failed
screening returns evidence to search and synthesis while the proposal
and compute budgets permit another round.

\noindent\ding{185}\
\textbf{\textit{Replay on full data and train the target model.}}
After a pass, we freeze all endpoints and operator versions, then replay
the recipe on the cached corpus to produce the curated data consumed
by the target model:
\begin{equation}
    \mathcal{D}^{\star}
    =\left\{x\in\mathcal{D}:
      A(x;\theta_{\mathrm{cons}})=1\right\}.
    \label{eq:data_curation_replay}
\end{equation}
The target model is then trained on $\mathcal{D}^{\star}$.
Development results guide recipe search and cross-scale validation, while held-out benchmarks are reserved strictly for evaluating the final model.

Cached scores are reused across recipe proposals, and this curation workflow is applied independently to the CPT and SFT candidate pools.

\section{Post-training}
\label{sec:posttrain}

Starting from the checkpoint obtained through continued pre-training, we develop
instruction-following and scientific reasoning capabilities through supervised
fine-tuning (SFT) followed by reinforcement learning (RL). Post-training
comprises three connected components. First, evidence-grounded synthesis expands
the instruction pool with scientific problems that require interpreting visual
evidence. Second, the data-selection procedure in
Section~\ref{sec:data_curation} curates the combined instruction pool, and
rank-based mixture optimisation determines how the retained sources contribute
to SFT. Third, Visual Evidence-Calibrated Reinforcement Learning (VEC-RL)
refines the SFT model using verifiable outcomes and differentiated token-level
credit.

\subsection{Evidence-Grounded Scientific Instruction Synthesis}
\label{sec:data_synthesis}

The curated CPT corpus provides a broad multimodal foundation, but
scientific instruction following additionally requires examples that
connect visual observations to supported conclusions.
Existing efforts generate question--answer pairs from scientific
figures and their associated document
context~\citep{sf_scigraphqa_2023,sf_multimodal_arxiv_2024}.
However, scientific figures often distribute observations,
experimental conditions, and conclusions across multiple panels.
Generating questions directly from paper summaries can introduce
unsupported inferential links or disclose the findings that the model
is expected to recover from the image.
Such leakage creates textual shortcuts, a concern also highlighted by
evaluations of visual dependence in multimodal
reasoning~\citep{sf_mmmupro_2024,sf_mathverse_2024,chen2024mmstar}.

Our synthesis procedure separates information used to construct and verify a
problem from information exposed in the question. Document context supports
figure interpretation and scientific validation; the question supplies necessary
premises while withholding the visual findings needed for the answer. Model
errors on development examples guide the problem types prioritised for
synthesis. The four stages below construct and review evidence-grounded
instructions from each retained document.

\noindent\ding{182}\ \textbf{\textit{Extract observations and provenance.}}
Given a document sample $d=(I,T)$, where $I$ is a multi-panel figure and $T$ is
its associated text, we extract local visual observations
$v\in\mathcal{V}_{\mathrm{vis}}$. These observations include coordinate ranges,
peak positions, band intensities, and spatial relations. Experimental
interventions are paired with their reference baselines or negative controls to
support later comparisons. Each observation records its panel location and
whether its interpretation is image-sufficient, image-plus-text, or
text-required. We represent unlabelled continuous-axis positions as bounded
intervals and propagate this uncertainty via numerical reasoning.

\noindent\ding{183}\ \textbf{\textit{Compose evidence-supported reasoning.}} We
distinguish perceptual readouts from the inferential operations applied to them,
following the compositional perspective of visual reasoning
synthesis~\citep{sf_cogs_2025}. Local inferences compare interventions with
controls, combine observations across panels, and derive quantities subject to
the recorded uncertainty. Relevant domain knowledge connects these observations
to scientific principles~\citep{sf_domaincqa_2025}, while experimental
conditions constrain the scope of each conclusion. For a target $y^{\star}$, we
organise the supporting inferences in a directed acyclic dependency
graph~\citep{sf_crit_2026}:
\begin{equation}
    \mathcal{G}=(\mathcal{V},\mathcal{E}),
    \qquad
    \mathcal{V}
    =\mathcal{V}_{\mathrm{vis}}\cup\mathcal{V}_{\mathrm{inf}},
    \label{eq:reasoning_graph}
\end{equation}
where $\mathcal{V}_{\mathrm{inf}}$ contains the selected inferential
steps, and $(u,v)\in\mathcal{E}$ indicates that $v$ depends on $u$.
Each inferential branch supporting $y^{\star}$ must be traceable to
visual observations under the stated premises.
The graph records the evidence and assumptions supporting the answer before question generation.

\noindent\ding{184}\ \textbf{\textit{Bound question context and generate explanations.}}
The graph and provenance annotations determine which information may
appear in the question.
We construct an authorised premise set $\mathcal{P}_{\mathrm{given}}$
containing definitions, notation, and experimental parameters needed
to interpret the figure.
For image-plus-text dependencies, the prompt may provide the context
needed to identify a condition or decode a label, while leaving the
corresponding visual finding to be read from the image.
Text-required information is included only when it supplies background
premises rather than the target finding or its intermediate
deductions.
We follow literature-based and graph-based multimodal task construction~\citep{sf_pmcmi_2025,sf_crit_2026}.

Conditioned on $I$, $\mathcal{G}$, and $\mathcal{P}_{\mathrm{given}}$, we
generate a question--response pair $(q,a)$. The question incorporates the
authorised premises and asks for a conclusion that requires interpreting the
figure. The response follows the graph's topological order, connecting
observations, comparisons, and scientific principles to the final answer without
exposing graph identifiers or construction metadata. The student-facing example
is $(I,q,a)$, while the original source document, graph, and provenance records
support data review.

\noindent\ding{185}\ \textbf{\textit{Review textual shortcuts and scientific
validity.}} We first assess whether the question can be answered without its
image, drawing on blind evaluation of visual dependence~\citep{sf_livexiv_2024}.
A text-only solver receives $q$, including its authorised premises, but not $I$,
the reference response $a$, or the complete document $T$. Its attempted answer
is then checked against the reference to flag potential textual shortcuts.
Examples solved correctly from text alone are flagged for a separate leakage
review against $T$ and $a$ to remove outcome-revealing statements.

Pairs passing this review are assessed by a multimodal scientific
judge with access to the figure, question, response, and supporting
records, following the use of cross-modal verification in scientific
question answering~\citep{sf_verisciqa_2025}.
The review checks agreement with visual evidence, support for each
inferential step, completeness, visual necessity, compliance with the
premise boundary, and the scope of scientific claims.
Flagged samples undergo critique-guided revision within a fixed
budget~\citep{sf_selfrefine_2023} and are reassessed before acceptance.
Samples that still fail the review are excluded.

\paragraph{Original instruction data.}
The original SFT collection contains 102.26M instruction examples from
general-purpose, scientific, spatial, and industrial datasets.
General-purpose and reasoning supervision draws on
Innovator-VL-Instruct-46M~\citep{wen2026innovator},
LLaVA-OneVision-1.5-Instruct~\citep{srcLLaVA2025},
Honey-Data-15M~\citep{srcHoney2026}, and
LLaVA-NeXT-780K~\citep{srcNext780K2025}.
Scientific sources include Llamole-MolQA for molecular
design~\citep{srcMolQA2024}, MolParser-7M for molecular structure
recognition~\citep{srcMolParser2025}, molecular structure and chemical
reaction instructions from Innovator-VL~\citep{wen2026innovator},
OmniScience for scientific image understanding~\citep{srcOmniScience2026},
and the SFE Competition 2025 training dataset,
denoted SFE-train~\citep{srcSFETrain2025}.
Spatial supervision draws on HoliSpatial-QA-2M~\citep{srcHoliSpatial2026},
LLaVA-OneVision-2-Spatial~\citep{srcOVTwo2026}, and
VisionFoundry-10K~\citep{srcVisionFoundry2026}.
Anomaly-Instruct-125K~\citep{srcAnomaly2025}, DDQA~\citep{srcDDQA2025}, and
MMR-AD~\citep{srcMMRAD2026} provide industrial inspection examples,
while DeepVision-103K supplies visual mathematical
reasoning data~\citep{srcDeepVision2026}.
Table~\ref{tab:sft_source_inventory} lists the source collections,
release identifiers, and candidate-record counts.

\paragraph{Construction of the SFT candidate pool.} Let
$\mathcal{D}_{\mathrm{syn}}$ denote the accepted synthetic examples and
$\mathcal{D}_{\mathrm{inst}}$ the original instruction collection described above. Combining the
existing and accepted synthetic samples gives the SFT candidate pool:
\begin{equation}
    \mathcal{D}_{\mathrm{SFT}}^{\mathrm{cand}}
    =\mathcal{D}_{\mathrm{inst}}\cup\mathcal{D}_{\mathrm{syn}}.
    \label{eq:sft_candidate_pool}
\end{equation}
We apply the consensus-driven score-range selection procedure from
Section~\ref{sec:data_curation} to this pool, preserving source,
domain, and intended-use metadata.
Synthetic descendants inherit the split of their source document, so
related examples remain within the same partition under the
train/development/test protocol of Section~\ref{sec:data_curation}.
The synthesis checks assess example validity, while downstream
recipe evaluation determines retention for SFT.
The resulting 7M-example retained pool supplies the domains whose proportions
are optimised next.

\subsection{Rank-Based Data Mixture Optimisation}
\label{sec:data_mixture}

After synthesis and curation, we determine how much SFT training to allocate to
each retained domain. Methods such as RegMix~\citep{liu2024regmix} and
Olmix~\citep{chen2026olmix} study data mixing for language models. For
multimodal post-training, the selection objective must combine performance on
tasks with different score scales. Aggregating raw scores can give
disproportionate influence to benchmarks with larger numerical variations. We
therefore compare candidate mixtures via within-benchmark rankings and learn a
surrogate of their relative quality. The procedure covers retained original and
synthetic instructions before the final SFT run.

\begin{figure*}[!t]
    \centering
    \includegraphics[width=\textwidth]{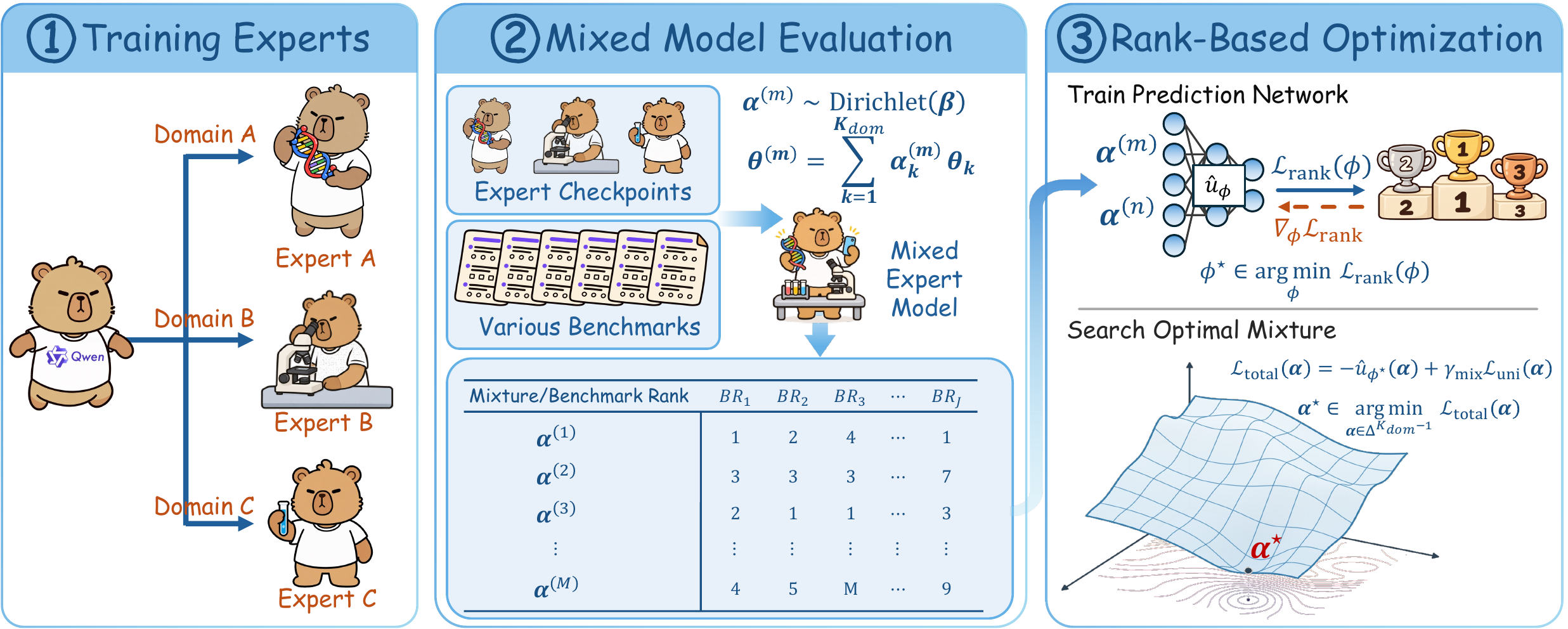}
    \caption{\textbf{Overview of rank-based data mixture optimisation.} \textbf{(1)} Experts
trained on retained source domains provide reusable proxy checkpoints.
\textbf{(2)} Dirichlet-sampled coefficients linearly merge expert parameters.
The merged models are evaluated and ranked separately on each development
benchmark. \textbf{(3)} Aggregated normalised ranks specify pairwise preferences
for fitting a ranking surrogate. With the surrogate fixed, mixture coefficients
balance predicted utility against a uniformity penalty and set SFT sampling
proportions. Table columns in step (2) index the $J$ development benchmarks;
the entry for mixture $m$ and benchmark $j$ is its rank $r_{mj}$.
Three domains illustrate the procedure.}
    \label{fig:data_mixture_pipeline}
\end{figure*}

Figure~\ref{fig:data_mixture_pipeline} summarises the procedure: source-specific
expert training, merged-model evaluation, and rank-based mixture optimisation.
The selected coefficients define the sampling proportions used for later SFT.

\paragraph{Candidate mixtures and proxy evaluation.} Let $K_{\mathrm{dom}}$ denote the number
of retained domains and $\{\mathcal{D}_k\}_{k=1}^{K_{\mathrm{dom}}}$ their training data.
Mixture coefficients lie on the probability simplex over the retained training
domains
\[
\Delta^{K_{\mathrm{dom}}-1}
=\left\{
\boldsymbol{\alpha}\in\mathbb{R}_{\geq0}^{K_{\mathrm{dom}}}
\,\middle|\,
\sum_{k=1}^{K_{\mathrm{dom}}}\alpha_k=1
\right\}.
\]
Following MergeMix~\citep{wang2026mergemix}, we use model merging as a proxy for
evaluating data mixtures. Given source-specific proxy checkpoints
$\boldsymbol{\theta}_1,\ldots,\boldsymbol{\theta}_{K_{\mathrm{dom}}}$ with a shared architecture
and parameterisation, we sample $M>1$ coefficient vectors and construct the
corresponding linearly merged proxy models:
\begin{equation}
\begin{aligned}
    \boldsymbol{\alpha}^{(m)}
    &\sim\operatorname{Dirichlet}(\beta_1,\ldots,\beta_{K_{\mathrm{dom}}}),\\
    \boldsymbol{\theta}^{(m)}
    &=\sum_{k=1}^{K_{\mathrm{dom}}}\alpha_k^{(m)}\boldsymbol{\theta}_k,
    \qquad m=1,\ldots,M,
\end{aligned}
\label{eq:mixture_proxy}
\end{equation}
where $\boldsymbol{\beta}\in\mathbb{R}_{>0}^{K_{\mathrm{dom}}}$ controls candidate sampling.
Each merged model is evaluated on $J$ development benchmarks. Let $s_{mj}$ denote candidate $m$'s score on
benchmark $j$, with all metrics oriented so that larger values indicate better
performance. These proxy evaluations rank candidate mixtures. The selected coefficients
then define the data-sampling distribution for SFT.

\paragraph{Ranking across benchmarks.} We score mixtures by averaging their
normalised benchmark ranks:
\begin{equation}
\begin{aligned}
    r_{mj}
    &=1+\sum_{n\ne m}
       \left(
       \mathbf{1}[s_{nj}>s_{mj}]
       +\tfrac{1}{2}\mathbf{1}[s_{nj}=s_{mj}]
       \right),\\
    u_m
    &=\frac{1}{J}\sum_{j=1}^{J}
      \frac{M-r_{mj}}{M-1}.
\end{aligned}
\label{eq:mixture_rank}
\end{equation}
Here $\mathbf{1}[\cdot]$ is the indicator function, $r_{mj}$ is the descending
rank with ties assigned their average rank, and larger $u_m\in[0,1]$ indicates
better aggregate performance. Every benchmark contributes equally on the same
bounded scale. The aggregate is invariant to strictly increasing transformations
of individual benchmark scores, including positive rescaling and additive
shifts. 

\paragraph{Learning and selecting the mixture.} A surrogate
$\hat{u}_{\phi}(\boldsymbol{\alpha})$ predicts relative mixture quality from the
coefficients. The aggregate ranks define the ordered preference pairs between
candidates using unequal scores:
\[
\mathcal{P}=\{(m,n):u_m>u_n\},
\]
excluding tied scores. We fit the surrogate by minimising the loss over ordered
candidate pairs:
\begin{equation}
\begin{aligned}
    \mathcal{L}_{\mathrm{rank}}(\phi)
    &=\sum_{(m,n)\in\mathcal{P}}
      \log\!\left(1+\exp[-\delta_{mn}(\phi)]\right),\\
    \delta_{mn}(\phi)
    &=\hat{u}_{\phi}(\boldsymbol{\alpha}^{(m)})
      -\hat{u}_{\phi}(\boldsymbol{\alpha}^{(n)}).
\end{aligned}
\label{eq:surrogate_training}
\end{equation}
For fitted surrogate parameters $\phi^{\star}$, we penalise mixture deviations
from the uniform distribution $\boldsymbol{\pi}=(1/K_{\mathrm{dom}},\ldots,1/K_{\mathrm{dom}})^{\top}$:
\begin{equation}
    \mathcal{L}_{\mathrm{uni}}(\boldsymbol{\alpha})
    =D_{\mathrm{KL}}
     (\boldsymbol{\alpha}\|\boldsymbol{\pi})
    =\sum_{k=1}^{K_{\mathrm{dom}}}\alpha_k\log(K_{\mathrm{dom}}\alpha_k),
    \label{eq:uniform_regularisation}
\end{equation}
where $0\log0$ is defined as $0$. Holding the fitted surrogate fixed, we select
mixture coefficients through
\begin{equation}
\begin{aligned}
    \mathcal{L}_{\mathrm{total}}(\boldsymbol{\alpha})
    &=-\hat{u}_{\phi^{\star}}(\boldsymbol{\alpha})
      +\gamma_{\mathrm{mix}}\mathcal{L}_{\mathrm{uni}}(\boldsymbol{\alpha}),\\
    \boldsymbol{\alpha}^{\star}
    &\in\operatorname*{arg\,min}_{
      \boldsymbol{\alpha}\in\Delta^{K_{\mathrm{dom}}-1}}
      \mathcal{L}_{\mathrm{total}}(\boldsymbol{\alpha}),
\end{aligned}
\label{eq:regularised_mixture_selection}
\end{equation}
where $\gamma_{\mathrm{mix}}\in[0,1]$ determines the weight of the uniformity penalty relative
to the fitted surrogate score.

\paragraph{Supervised fine-tuning with the selected mixture.}
The selected coefficients define the SFT sampling distribution
\begin{equation}
    p_{\mathrm{SFT}}(x,a)
    =\sum_{k=1}^{K_{\mathrm{dom}}}\alpha_k^{\star}p_k(x,a),
    \qquad x=(I,q),
    \label{eq:sft_mixture_distribution}
\end{equation}
where $p_k$ denotes the example probability distribution within retained domain
$k$. From the CPT checkpoint, we optimise supervised response likelihood under
the selected training probability distribution:
\begin{equation}
    \mathcal{L}_{\mathrm{SFT}}(\theta)
    =-\mathbb{E}_{(x,a)\sim p_{\mathrm{SFT}}}
      \left[\log\pi_{\theta}(a\mid x)\right].
    \label{eq:sft_objective}
\end{equation}
For synthetic examples, the response includes the reviewed
explanation and final answer, while document context and construction
graphs remain review metadata.
The resulting SFT checkpoint initialises the RL stage below.

\subsection{Visual Evidence-Calibrated Reinforcement Learning}
\label{sec:vec_rl}

Following continued pre-training and supervised fine-tuning, we further refine
InnovatorVL-v2 through reinforcement learning with verifiable outcomes. Standard
group-based policy optimisation assigns a common sequence advantage to every
generated token, despite the different roles of visual observation and subsequent
reasoning. This can obscure the contribution of individual steps: a valid visual
observation may appear in an unsuccessful response because of a later reasoning
error, while high image affinity does not necessarily imply useful visual
grounding. To obtain more informative policy updates, we build Visual Evidence-Calibrated Reinforcement Learning (VEC-RL) on Outcome-Conditioned Visual Credit (OVC)~\citep{OVC}. It separates
the measurement of visual association from its conversion into learning credit.

\paragraph{Group-based outcome supervision.} For image--question input
$x=(I,q)$, the behaviour policy samples $G$ responses. Each response
$y_i=(y_{it})_{t=1}^{T_i}$ receives reward $R_i$; its group-relative advantage
and sign are defined by
\begin{equation}
  A_i = \frac{R_i-\bar R_{g(i)}}{s_{g(i)}+\epsilon_A},
  \qquad c_i=\operatorname{sign}(A_i),
  \label{eq:vec_advantage}
\end{equation}
where $g(i)$ denotes the response group, and $\bar R_{g(i)}$ and $s_{g(i)}$
are its reward mean and standard deviation; $\epsilon_A=10^{-6}$ is the additive
stabiliser for reward standardisation. Group-relative advantages measure response quality rather than the correctness of individual reasoning steps.

\paragraph{Context-relative visual evidence.} We use hidden states from
intermediate layer $L_{\mathrm{pred}}=16$ to characterise how each generated
token relates to its visual input. Let $h_{it}\in\mathbb R^H$ be the state predicting $y_{it}$, while
$g_i^{\mathrm{img}}$ and $g_i^{\mathrm{ctx}}$ are the mean-pooled states at
image and non-image prompt positions, respectively. With the response-wise
inverse-standard-deviation scaling $S_i$, we construct the predictive and
relative-visual features:
\begin{equation}
\begin{aligned}
  \rho_{it} &=
  \cos(S_i h_{it},S_i g_i^{\mathrm{img}})
  -\cos(S_i h_{it},S_i g_i^{\mathrm{ctx}}),\\
  z_{it} &= \big[(1-p_{it})h_{it};\,\rho_{it}\big],
\end{aligned}
\label{eq:vec_representation}
\end{equation}
where $p_{it}=\pi_\theta(y_{it}\mid x_i,y_{i,<t})$ is the sampled-token
probability. The same scaling is applied to the token and both prompt
prototypes; its standard deviations are bounded below by $\epsilon_\sigma$
before inversion. The coordinate
$\rho_{it}$ measures image affinity relative to contextual affinity, while
$(1-p_{it})h_{it}$ retains prediction-aware information. Visual association
enters the credit estimator as an input feature.

\paragraph{Outcome-calibrated credit estimation.}
For $c\in\{-1,+1\}$, let $\mathcal T_c$ contain valid tokens from responses
with $c_i=c$, and define $M_c=\sum_{(i,t)\in\mathcal T_c}|A_i|$.
We compute advantage-weighted reference features and within-side variation:
\begin{equation}
\begin{aligned}
  \mu_c^{(0)} &= \frac{1}{M_c}
    \sum_{(i,t)\in\mathcal T_c}|A_i|z_{it},\\
  q_k &= \sum_{c\in\{-1,+1\}}\frac{1}{M_c}
    \sum_{(i,t)\in\mathcal T_c}|A_i|
       \big(z_{it,k}-\mu_{c,k}^{(0)}\big)^2.
\end{aligned}
\label{eq:vec_moments}
\end{equation}
We regularise the diagonal variation to obtain a positive diagonal metric
$D=\operatorname{diag}(d)$, with entries
\begin{equation}
  d_k=\epsilon_D+
  \max\!\left\{(1-\eta)q_k+\eta\bar q,\;r_{\min}\bar q\right\},
  \label{eq:vec_metric}
\end{equation}
where $\epsilon_D=10^{-8}$ is the diagonal ridge term, and
$\bar q=(H+1)^{-1}\sum_{k=1}^{H+1}q_k$ is the mean variation across all
$H+1$ coordinates of $z_{it}$: the $H$ predictive-feature coordinates and
the relative-visual coordinate. Given $D\succ0$, we compute the initial evidence
from the contrast between distances to the negative- and positive-advantage
references,
\begin{equation}
  e^{(0)}_{it}=
  \|z_{it}-\mu_-^{(0)}\|_{D^{-1}}^2
  -\|z_{it}-\mu_+^{(0)}\|_{D^{-1}}^2.
  \label{eq:vec_initial_evidence}
\end{equation}
To reduce sensitivity to noisy initial references, we perform one soft
refinement ($N_{\mathrm{ref}}=1$). For each side, $\tau_c$ is the standard
deviation of $c\,e^{(0)}_{it}$ over $\mathcal T_c$, bounded below by
$\epsilon_\tau$. The soft weights
$u_{it}=\operatorname{sigmoid}(c_i e^{(0)}_{it}/\tau_{c_i})$ yield the reference
update:
\begin{equation}
  \mu_c^*=
  \frac{\sum_{(i,t)\in\mathcal T_c}|A_i|u_{it}z_{it}}
       {\sum_{(i,t)\in\mathcal T_c}|A_i|u_{it}}.
  \label{eq:vec_refinement}
\end{equation}
To obtain final evidence $e_{it}$, we use $\mu_+^*$ and $\mu_-^*$ in
Eq.~\eqref{eq:vec_initial_evidence}. Equivalently, writing
$\bar\mu^*=(\mu_+^*+\mu_-^*)/2$,
\begin{equation}
  e_{it}=2(\mu_+^*-\mu_-^*)^\top D^{-1}
              (z_{it}-\bar\mu^*).
  \label{eq:vec_contrast}
\end{equation}
Credit depends on outcome-side contrasts scaled by feature variation.

\paragraph{Policy optimisation.} We normalise positive token weights from signed
evidence across the actor mini-batch:
\begin{equation}
\begin{aligned}
  \hat w_{it} &= \lambda_{\min}+
  (\lambda_{\max}-\lambda_{\min})
  \operatorname{sigmoid}\!\left(\frac{c_i e_{it}}{\tau_{c_i}}\right),\\
  Z&=\frac{1}{N}\sum_{i,t}\hat w_{it},\qquad
  w_{it}=\frac{\hat w_{it}}{Z},\qquad
  \widetilde A_{it}=\operatorname{sg}(w_{it})A_i,
\end{aligned}
\label{eq:vec_weights}
\end{equation}
where $\lambda_{\min}=0.8$ and $\lambda_{\max}=1.2$ bound the raw token
weights $\hat w_{it}$ before normalisation, $N$ is the valid-token count,
and $\operatorname{sg}$ denotes stop-gradient. If $A_i=0$, we set $\hat w_{it}=\lambda_{\min}$. The weights have
unit global token mean, retain advantage signs, and redistribute update strength
across and within responses.

We optimise these weighted advantages with GSPO-token~\citep{zheng2025group}.
Let $\ell_{it}(\theta)=\log\pi_\theta(y_{it}\mid x_i,y_{i,<t})$. The
sequence-level importance ratio and its surrogate, which retains token-specific
gradients, are defined by
\begin{equation}
\begin{aligned}
  r_i(\theta)&=\exp\!\left(
    \frac{1}{T_i}\sum_t
    [\ell_{it}(\theta)-\ell_{it}(\theta_{\mathrm{old}})]\right),\\
  \widetilde r_{it}(\theta)&=
    \operatorname{sg}(r_i(\theta))
    \exp\!\left(\ell_{it}(\theta)
           -\operatorname{sg}(\ell_{it}(\theta))\right).
\end{aligned}
\label{eq:vec_ratios}
\end{equation}
The actor minimises the clipped policy objective below using calibrated,
detached token advantages:
\begin{equation}
\begin{aligned}
 \mathcal L_{\mathrm{RL}}=-\frac{1}{B}
 \sum_{i=1}^{B}\frac{1}{T_i}\sum_{t=1}^{T_i}
 \min\big\{&\widetilde r_{it}\widetilde A_{it},\\
 &\operatorname{clip}(\widetilde r_{it},
 1-\epsilon_l,1+\epsilon_h)\widetilde A_{it}\big\},
\end{aligned}
\label{eq:vec_objective}
\end{equation}
where $B$ is the number of responses in the actor mini-batch. The lower and
upper clipping offsets are $\epsilon_l=3\times10^{-4}$ and
$\epsilon_h=4\times10^{-4}$, giving the importance-ratio clipping interval
$[1-\epsilon_l,1+\epsilon_h]=[0.9997,1.0004]$.
Although $\widetilde r_{it}$ equals $r_i$ in the forward pass,
its derivative retains the individual token log-probability gradient.
VEC-RL therefore preserves sequence-level clipping while assigning
differentiated credit to tokens. Because detached calibration reuses existing rollouts during training, it introduces no inference-time overhead.

\section{Infrastructure}
\label{sec:infrastructure}

\subsection{Data Curation Infrastructure}
\label{sec:data_curation_infrastructure}

We support the CPT and SFT curation workflow in Section~\ref{sec:data_curation}
by extending Data-Juicer~\citep{chen2025datajuicer2} and Data-Juicer
Sandbox~\citep{chen2025datajuicer}. Data preparation uses Data-Juicer's
distributed execution layer on Ray~\citep{moritz2018ray}, with added multimodal
format conversion and a statistics-only mode that retains samples and their
operator scores for reuse across recipe trials. Sandbox constructs candidate
pools and ranks recipes by downstream development metrics against random
controls, with configurable model adapters supporting proxy training and
larger-model validation.

\subsection{Training Infrastructure Adaptations}
\label{sec:training_infrastructure}

\subsubsection{Data Configuration and Processing}

We build our training infrastructure on \texttt{ms-swift}~\citep{zhao2025swift}
and adapt its data-loading pipeline to support configurable mixtures of training
data. Specifically, we modify the data loader to mix data sources according to
user-specified proportions, enabling explicit control over the composition of
the training data. We also revise the data-parallel (DP) sharding logic and the
multimodal processing components to support this configurable data-loading
workflow across distributed training processes.

\subsubsection{Performance Optimisation and Acceleration}

Image preprocessing adds latency to the training pipeline, particularly when
images exceeding the specified size limits require compression. To reduce this
overhead, we use Ray~\citep{moritz2018ray} as the distributed execution
framework and distribute preprocessing tasks across machines. We prefetch and preprocess the next image batch asynchronously,
overlapping image preprocessing with model computation.

\Needspace{6\baselineskip}
\subsection{Inference and Evaluation Infrastructure}
\label{sec:inference_infrastructure}

\subsubsection{Evaluation Framework and Backend Adaptations}

We use \texttt{lmms-eval}~\citep{zhang2025lmmseval} as our primary
evaluation framework, with vLLM~\citep{kwon2023vllm} and
SGLang~\citep{zheng2024sglang} as inference backends.
We modify both backends to improve inference efficiency
and shorten evaluation turnaround time, enabling faster
experimental iteration.

\subsubsection{Shared Experiment Submission and GPU Utilisation}

We provide a WebUI integrated with a distributed task-submission framework,
allowing users on different training nodes to independently submit evaluation
experiments. The submission framework runs evaluation jobs on idle cluster machines and supports concurrent submissions.

To efficiently use GPUs left idle by training workloads, we empirically
characterise the relationship between inference speed, request concurrency, and
the number of allocated GPUs. We use the measurements to choose concurrency levels and GPU allocations that minimise communication overhead. Evaluation jobs can use scattered idle GPUs across the
training cluster, accelerating the feedback cycle.

\subsubsection{Evaluation Correctness and Cross-Backend Validation}

We also fix implementation bugs in the inference backends that could affect
evaluation correctness. We assess models with both vLLM and SGLang and
cross-check their results to identify potential discrepancies between backend
implementations.

\section{Evaluation}
\label{sec:evaluation}

We evaluate \textbf{InnovatorVL-v2} on 22 benchmarks spanning general multimodal
understanding, scientific understanding, and spatial understanding. The
evaluation examines whether stronger scientific capabilities can be achieved
alongside competitive performance on general and spatial tasks. InnovatorVL-v2 achieves the highest average in each
category and the largest margin on scientific tasks.

\subsection{Compared Models}
\label{sec:compared_models}

We compare InnovatorVL-v2 with Qwen3-VL-8B~\citep{bai2025qwen3vl},
Gemma4-12B-IT~\citep{gemmateam2026gemma4},
InternVL3.5-8B~\citep{wang2025internvl35}, and
Step3-VL-10B~\citep{huang2026step3vl}, covering several recent open-weight
multimodal model families at broadly comparable scales. We also evaluate Qwen3.5-9B (the publicly released post-trained model from
the same family) and Qwen3.5-9B-Base (our initial
checkpoint)~\citep{qwenteam2026qwen35}.

\subsection{Benchmarks and Metrics}
\label{sec:evaluation_benchmarks}

\paragraph{General multimodal understanding.}
We use 12 benchmarks covering complementary visual capabilities.
AI2D~\citep{kembhavi2016ai2d} and ChartQA~\citep{masry2022chartqa}
evaluate diagram and chart understanding.
InfographicVQA~\citep{mathew2022infographicvqa},
DocVQA~\citep{mathew2021docvqa}, OCRBench~\citep{liu2024ocrbench}, and
SEED-Bench-2-Plus~\citep{li2024seedbench2plus} assess document,
text, and information-rich visual understanding.
MMBench~\citep{liu2024mmbench} and MMStar~\citep{chen2024mmstar}
provide broader assessments of multimodal perception and understanding.
MME-RealWorld (EN)~\citep{zhang2025mmerealworld},
RealWorldQA~\citep{xai2024realworldqa}, and
V$^{*}$Bench~\citep{wu2024vstar} probe performance in realistic visual
scenes, including challenges involving fine visual details.
SimpleVQA~\citep{cheng2025simplevqa} evaluates multimodal factuality.
We use the validation splits of InfographicVQA, DocVQA, and MMStar, and the English
development split of MMBench.

\paragraph{Scientific understanding.} We evaluate 8 benchmarks spanning
scientific visual interpretation, chemistry, and protein understanding. EMVista,
MolParse, and OpenRxn~\citep{wen2026innovator} assess electron microscopy
understanding, molecular structure parsing, and chemical reaction understanding,
respectively. ScienceQA~\citep{lu2022scienceqa} covers multimodal science
questions, while RxnBench (EN)~\citep{li2025rxnbench} evaluates reaction
understanding grounded in scientific literature. We also include SmolInstruct-v2 (a task variant of SMolInstruct~\citep{yu2024llasmol}),
ProteinLMBench~\citep{shen2024proteinlmbench}, and the English version of
Scientists' First Exam, denoted SFE (EN)~\citep{zhou2025sfe}.

\paragraph{Spatial understanding.} We assess spatial relationships in embodied
scenes using EmbSpatial-Bench~\citep{du2024embspatial} and real-world embodied
understanding using ERQA~\citep{geminiroboticsteam2025erqa}.

\paragraph{Score aggregation.} We report benchmark-specific metrics on a 0--100
scale in Table~\ref{tab:evaluation_detailed}, with higher scores indicating
better performance. Metric definitions and any within-benchmark aggregation are
described in Appendix~\ref{app:evaluation_details}. For each category $c$, we
compute an unweighted average across its benchmarks:
\begin{equation}
  \operatorname{Avg}_{c}(m)
  = \frac{1}{|\mathcal{B}_{c}|}
    \sum_{b \in \mathcal{B}_{c}} s_b(m),
  \label{eq:evaluation_average}
\end{equation}
where $s_b(m)$ is model $m$'s score on benchmark $b$, and General, Science, and
Spatial comprise 12, 8, and 2 benchmarks, respectively. Category averages and
performance margins are computed from full-precision scores before rounding to
two decimal places.

\subsection{Implementation Details}
\label{sec:evaluation_implementation}

\paragraph{Training configuration.}
Our model is initialised from Qwen3.5-9B-Base.
Continued pre-training (CPT) uses a global batch size of 512 with sequence
packing enabled.
The learning rate warms up over the first $10\%$ of training steps to
$1\times10^{-5}$ and then follows a cosine decay to $5\times10^{-6}$.
Supervised fine-tuning (SFT) uses the same global batch size, with no
warmup and a cosine learning-rate decay from $5\times10^{-6}$ to
$1\times10^{-6}$.
Both stages run on 128 NVIDIA A100 GPUs with a maximum sequence length
of 4,096 tokens and right truncation. 
The final CPT and SFT corpora contain 43.6 billion tokens and 7 million
examples, respectively.
Further training details are provided in
Appendix~\ref{app:training_details}.
All reported results use a single final checkpoint obtained after CPT, SFT,
and RL, evaluated against publicly released baseline checkpoints.

\paragraph{Evaluation configuration.} All models are evaluated using
\texttt{lmms-eval}~\citep{zhang2025lmmseval} with vLLM~\citep{kwon2023vllm}
on NVIDIA A100 GPUs under identical tasks, prompts, metrics, and grading
procedures. We follow the default \texttt{lmms-eval} splits for all
benchmarks; full split, metric, and grading details are provided in
Appendix~\ref{app:evaluation_details}.

\subsection{Comparative Results}
\label{sec:evaluation_results}

\begin{figure*}[t]
  \centering
  \includegraphics[width=\textwidth]{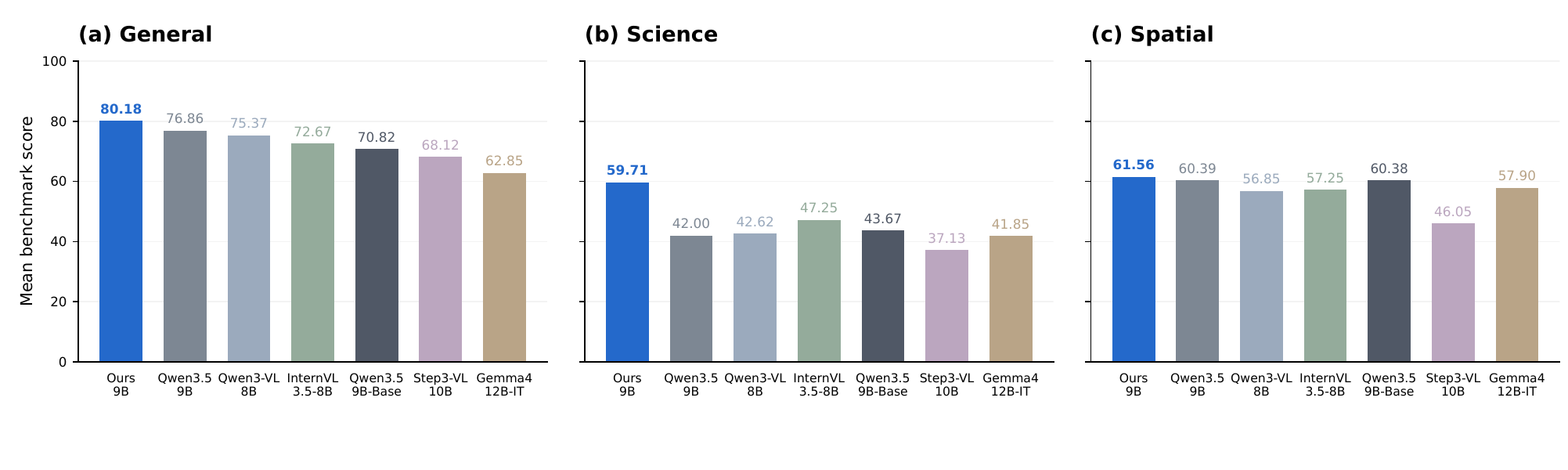}
  \caption{\textbf{Category-level performance.} Panels (a), (b), and
(c) report unweighted averages over 12 general, 8 scientific, and 2
spatial benchmarks, respectively. Blue
bars denote InnovatorVL-v2 (Ours), and the remaining bars represent the six
baselines, including Qwen3.5-9B-Base. Models appear in the same order across
panels, sorted by their General scores. All panels use the same 0--100 scale,
with higher scores indicating better performance. Detailed results are
provided in Table~\ref{tab:evaluation_detailed}.}
  \label{fig:evaluation_summary}
\end{figure*}

\paragraph{Strong performance across all three categories.}
As shown in Figure~\ref{fig:evaluation_summary}, InnovatorVL-v2 achieves
\textbf{80.18}, \textbf{59.71}, and \textbf{61.56} on General, Science, and
Spatial understanding, outperforming the strongest baseline in each category
by \textbf{3.32} (Qwen3.5-9B), \textbf{12.46} (InternVL3.5-8B), and
\textbf{1.17} (Qwen3.5-9B) points, respectively. Compared to Qwen3.5-9B,
InnovatorVL-v2 improves on \textbf{21 of the 22 benchmarks}, delivering
substantial scientific gains alongside consistent improvements in general
and spatial tasks.

\paragraph{Substantial gains in scientific understanding.}
The Science average of 59.71 exceeds Qwen3.5-9B by 17.70 points.
The largest gains occur in molecular structure parsing and reaction
understanding.
Our model reaches \textbf{75.40} on MolParse and \textbf{56.50} on OpenRxn,
surpassing the strongest baseline on each task by \textbf{56.35}
(InternVL3.5-8B) and \textbf{40.85} (Qwen3.5-9B-Base) points, respectively.
It also achieves the highest scores on EMVista (49.62) and RxnBench (EN)
(89.05).

\paragraph{Broad general multimodal improvements.}
Our model achieves the highest score on \textbf{11 of the 12 general
benchmarks} in Table~\ref{tab:evaluation_detailed}.
Compared with Qwen3.5-9B, it improves MME-RealWorld (EN) from 60.08 to 71.33
and V$^{*}$Bench from 84.29 to 90.58, corresponding to gains of 11.25
and 6.29 points.
It also achieves 89.24 on ChartQA, 87.69 on InfographicVQA, and 96.76
on DocVQA.

\begin{table*}[!t]
  \centering
  \small
  \setlength{\tabcolsep}{5pt}
  \setlength{\arrayrulewidth}{0.4pt}
  \arrayrulecolor{black}
  \caption{Benchmark results across general, scientific, and spatial understanding. Best scores in each row are highlighted in \textbf{bold}. }
  \vspace{-5pt}
  \label{tab:evaluation_detailed}
  \resizebox{\textwidth}{!}{%
  \begin{tabular}{l|c|cccccc}
    \toprule
    Benchmark
    & \shortstack{InnovatorVL-v2}
    & \shortstack{Qwen3-VL\\8B}
    & \shortstack{Gemma4\\12B-IT}
    & \shortstack{InternVL3.5\\8B}
    & \shortstack{Step3-VL\\10B}
    & \shortstack{Qwen3.5\\9B}
    & \shortstack{Qwen3.5\\9B-Base} \\
    \midrule
    \rowcolor{sectionblue}
    \multicolumn{8}{l}{\textit{General}} \\
    AI2D & \textbf{88.34} & 83.74 & 77.49 & 82.22 & 83.55 & 85.46 & 63.28 \\
    ChartQA & \textbf{89.24} & 85.24 & 52.12 & 87.20 & 59.68 & 85.28 & 61.04 \\
    InfographicVQA (val) & \textbf{87.69} & 83.72 & 53.86 & 74.23 & 71.27 & 83.34 & 76.70 \\
    DocVQA (val) & \textbf{96.76} & 93.66 & 83.10 & 92.37 & 92.33 & 94.98 & 92.60 \\
    MMBench (EN dev) & \textbf{87.97} & 83.67 & 81.62 & 83.51 & 85.47 & 85.48 & 86.34 \\
    MME-RealWorld (EN) & \textbf{71.33} & 63.29 & 35.02 & 62.66 & 30.32 & 60.08 & 46.79 \\
    MMStar & \textbf{73.15} & 59.94 & 67.11 & 66.38 & 63.24 & 70.52 & 71.92 \\
    OCRBench & \textbf{88.20} & 87.00 & 77.80 & 83.20 & 85.30 & 83.10 & 86.30 \\
    RealWorldQA & \textbf{76.73} & 68.76 & 65.23 & 63.53 & 63.66 & 74.51 & 72.81 \\
    SEED-Bench-2-Plus & \textbf{72.38} & 71.28 & 68.25 & 70.58 & 69.35 & 70.84 & 64.08 \\
    V$^{*}$Bench & \textbf{90.58} & 84.82 & 52.36 & 70.68 & 67.02 & 84.29 & 82.20 \\
    SimpleVQA & 39.80 & 39.31 & 40.27 & 35.47 & \textbf{46.24} & 44.40 & 45.73 \\
    \midrule
    \rowcolor{sectionblue}
    \multicolumn{8}{l}{\textit{Science}} \\
    EMVista & \textbf{49.62} & 44.27 & 39.30 & 46.81 & 43.03 & 43.35 & 37.84 \\
    ScienceQA & 93.89 & 91.91 & 89.39 & \textbf{95.94} & 85.76 & 93.35 & 89.53 \\
    MolParse & \textbf{75.40} & 4.35 & 4.95 & 19.05 & 4.25 & 7.00 & 5.20 \\
    OpenRxn & \textbf{56.50} & 9.25 & 12.60 & 14.05 & 12.70 & 14.40 & 15.65 \\
    RxnBench (EN) & \textbf{89.05} & 82.75 & 85.31 & 80.46 & 73.70 & 88.52 & 87.67 \\
    SmolInstruct-v2 & 27.08 & 20.15 & 24.18 & \textbf{40.27} & 6.87 & 14.38 & 27.44 \\
    ProteinLMBench & 61.97 & 59.32 & 56.67 & 61.76 & 56.25 & 54.77 & \textbf{65.89} \\
    SFE (EN) & 24.13 & \textbf{28.98} & 22.41 & 19.63 & 14.44 & 20.24 & 20.12 \\
    \midrule
    \rowcolor{sectionblue}
    \multicolumn{8}{l}{\textit{Spatial}} \\
    EmbSpatial-Bench & \textbf{77.36} & 74.90 & 73.54 & 73.24 & 68.10 & 75.77 & 75.00 \\
    ERQA & \textbf{45.75} & 38.80 & 42.25 & 41.25 & 24.00 & 45.00 & \textbf{45.75} \\
    \bottomrule
  \end{tabular}%
  }
\end{table*}

\paragraph{Spatial performance.} Our model reaches 77.36 on EmbSpatial-Bench
(+1.59 over Qwen3.5-9B) and 45.75 on ERQA (+0.75 over Qwen3.5-9B, matching
Qwen3.5-9B-Base), yielding the highest Spatial average of 61.56.

\subsection{Accuracy and Response Efficiency}
\label{sec:evaluation_response_efficiency}

\begin{figure*}[!t]
  \centering
  \includegraphics[width=0.90\textwidth]{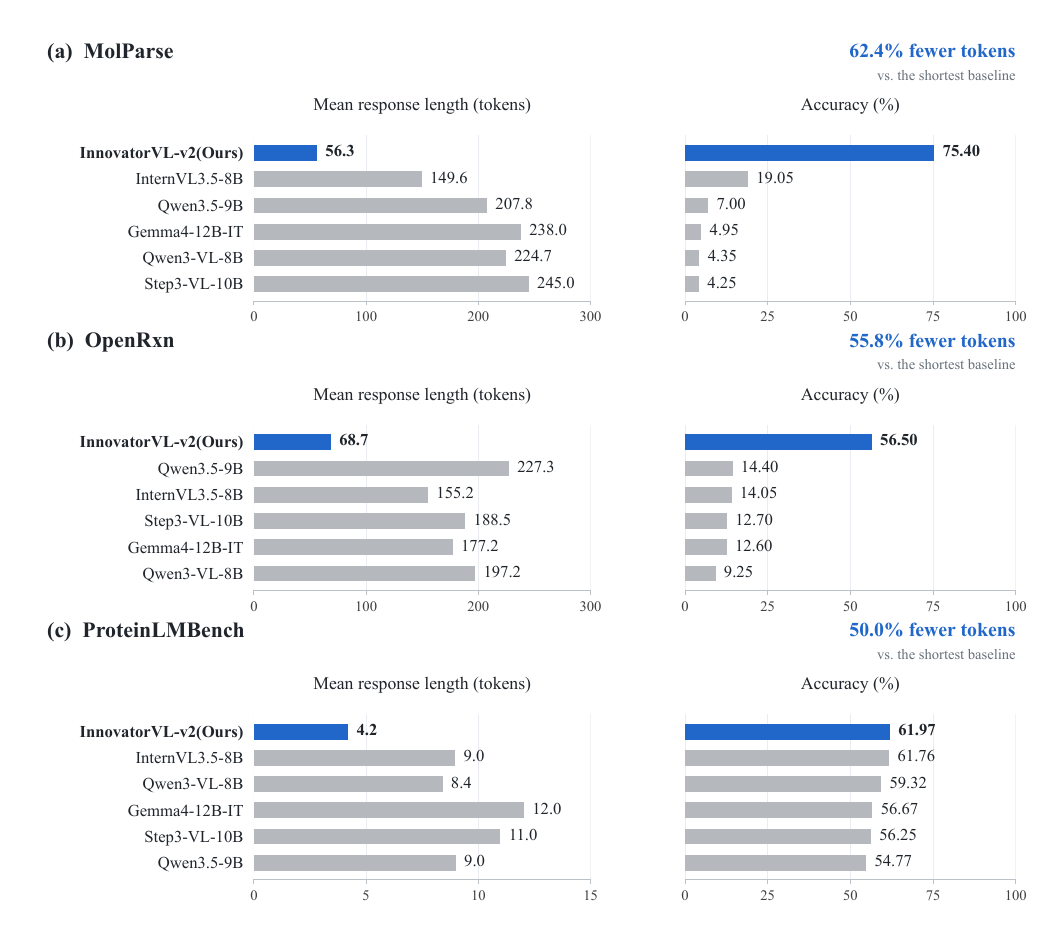}
  \caption{\textbf{Accuracy and response length on scientific tasks.}
  Each panel compares mean response length (left) and accuracy (right)
for InnovatorVL-v2 (blue) against five post-trained baselines (grey).
  Table~\ref{tab:evaluation_detailed} additionally reports Qwen3.5-9B-Base.
  }
  \label{fig:accuracy_response_length}
\end{figure*}

Beyond accuracy, we examine the length of generated responses on three
scientific benchmarks. As illustrated in
Figure~\ref{fig:accuracy_response_length}, InnovatorVL-v2 produces the shortest
responses among the models compared, averaging \textbf{56.3}, \textbf{68.7}, and
\textbf{4.2} tokens on MolParse, OpenRxn, and ProteinLMBench, respectively.
These lengths are approximately \textbf{62\%}, \textbf{56\%}, and \textbf{50\%}
lower than those of the shortest-response baseline on each task. At the same time, InnovatorVL-v2 attains \textbf{75.40\%} accuracy on MolParse
and \textbf{56.50\%} on OpenRxn---exceeding the strongest baselines in Table~\ref{tab:evaluation_detailed} by
\textbf{56.35} and \textbf{40.85} percentage points---and leads all
post-trained baselines on ProteinLMBench with \textbf{61.97\%} accuracy,
demonstrating that higher scientific accuracy does not require verbose outputs.

\clearpage
\section{Conclusion and Future Work}
\label{sec:conclusion}

We presented InnovatorVL-v2, a dense 9B-parameter multimodal model that strengthens
scientific understanding alongside general visual capabilities. Feedback-driven
data cleaning and failure-guided, evidence-grounded synthesis jointly shape the
quality and coverage of the training pool. Rank-based mixture optimisation
determines how the retained sources contribute to supervised learning, while
Visual Evidence-Calibrated Reinforcement Learning refines the resulting model
via outcome-calibrated token-level credit assignment. Across 22 benchmarks, InnovatorVL-v2 outperforms Qwen3.5-9B on 21
benchmarks, improving the general and scientific category averages by 3.32 and
17.70 points, respectively.

Looking ahead, we plan to scale this data-centric paradigm across larger model
capacities, longer multimodal contexts, and broader scientific disciplines.
Building on our failure-guided synthesis and consensus curation pipeline, we
aim to automate continuous data iteration for more complex, multi-step visual
reasoning and long-horizon scientific workflows. On the post-training side, we
will further extend outcome-calibrated credit assignment to finer-grained
intermediate reasoning steps and richer verifiable scientific environments.
Ultimately, we hope to expand InnovatorVL-v2 towards open-ended scientific
discovery and industrial deployment, enabling reliable generalisation to
previously unseen tasks and real-world domain workflows.

\clearpage
\bibliographystyle{unsrtnat}
\begingroup
\setlength{\parfillskip}{0pt plus 1fil}
\bibliography{main}
\endgroup

\clearpage
\appendix
\section{Training Details}
\label{app:training_evaluation_details}
\label{app:training_details}

\subsection{Training Infrastructure and Parallelism}

We implement our training infrastructure as a modified variant of
\texttt{ms-swift}~\citep{zhao2025swift}.
Both continued pre-training (CPT) and supervised fine-tuning (SFT) run
on 128 NVIDIA A100 GPUs distributed across 16 nodes, with eight GPUs
per node and one training process per GPU.
The two stages share the same parallel configuration and use the
Megatron distributed optimiser.
Table~\ref{tab:training_configuration} summarises the configuration.

We use tensor parallelism of degree 4 and data parallelism of degree 32.
Pipeline parallelism and context parallelism both have degree 1,
and virtual pipeline parallelism is disabled.
Sequence parallelism is enabled within each tensor-parallel group.
Each data-parallel replica processes eight sequences per micro-step,
and gradients are accumulated over two micro-steps per optimiser update.
The resulting global batch size is
\begin{equation}
  B_{\mathrm{global}} = 32 \times 8 \times 2 = 512.
  \label{eq:appendix_global_batch}
\end{equation}
Both stages pack sequences to 4,096 tokens, also the maximum sequence length.
Overlength sequences are truncated from the right. Batch sizes count packed
sequences and may thus include more original examples.

\subsection{Training Data and Learning-Rate Schedules}
\label{app:training_schedules}

\paragraph{Continued pre-training.} After data curation, the final
CPT corpus contains 43.6 billion tokens. The learning rate warms up to
$1\times10^{-5}$ over the first $10\%$ of training steps, then follows a cosine
decay to $5\times10^{-6}$ over the remaining steps.

\paragraph{Supervised fine-tuning.}
The original instruction collection $\mathcal{D}_{\mathrm{inst}}$ contains
102.26 million examples from the source collections in
Table~\ref{tab:sft_source_inventory}. Accepted synthetic examples $\mathcal{D}_{\mathrm{syn}}$
are merged with this collection before joint data selection
(Section~\ref{sec:data_synthesis}). The final retained SFT dataset contains
7 million examples.
SFT uses no learning-rate warmup.
Its learning rate follows a cosine decay from $5\times10^{-6}$
to $1\times10^{-6}$.
The hardware, parallelism, batch sizes, sequence packing, and
truncation settings are identical to those used for CPT.

\begin{table*}[t]
  \centering
  \small
  \caption{Training configuration for CPT and SFT. Micro batch size is measured per
data-parallel replica, and global batch size includes gradient accumulation.
Dataset sizes refer to the final corpus prepared for each training stage.}
  \label{tab:training_configuration}
  \setlength{\tabcolsep}{10pt}
  \renewcommand{\arraystretch}{1.12}
  \begin{tabular}{lcc}
    \toprule
    Setting & CPT & SFT \\
    \midrule
    Final dataset size & 43.6B tokens & 7M examples \\
    Warmup ratio & $10\%$ & $0\%$ \\
    Learning rate at start of cosine decay
      & $1\times10^{-5}$ & $5\times10^{-6}$ \\
    Final learning rate & $5\times10^{-6}$ & $1\times10^{-6}$ \\
    Learning-rate decay & Cosine & Cosine \\
    \midrule
    \multicolumn{3}{l}{\textit{Shared infrastructure and configuration}} \\
    Training infrastructure
      & \multicolumn{2}{c}{Modified \texttt{ms-swift}} \\
    Hardware & \multicolumn{2}{c}{16 nodes $\times$ 8 A100 GPUs} \\
    Tensor parallelism (TP) & \multicolumn{2}{c}{4} \\
    Pipeline parallelism (PP) & \multicolumn{2}{c}{1} \\
    Virtual pipeline parallelism & \multicolumn{2}{c}{Disabled} \\
    Context parallelism (CP) & \multicolumn{2}{c}{1} \\
    Data parallelism (DP) & \multicolumn{2}{c}{32} \\
    Sequence parallelism & \multicolumn{2}{c}{Enabled} \\
    Micro batch size & \multicolumn{2}{c}{8} \\
    Gradient accumulation steps & \multicolumn{2}{c}{2} \\
    Global batch size & \multicolumn{2}{c}{512} \\
    Sequence packing & \multicolumn{2}{c}{Enabled} \\
    Sequence length
      & \multicolumn{2}{c}{4,096 tokens} \\
    Truncation side & \multicolumn{2}{c}{Right} \\
    \bottomrule
  \end{tabular}
\end{table*}

\paragraph{Reinforcement learning.}
RL training starts from the SFT checkpoint.
Each optimisation step draws $64$ prompts and samples $G=8$
responses per prompt from the current policy, forming a global
actor mini-batch of $512$ responses, with a forward micro-batch
of one response per GPU. RL runs for 50 optimisation steps, corresponding to
3,200 prompt draws and 25,600 sampled responses
(Table~\ref{tab:rl_training_configuration}).
The predictive layer is $L_{\mathrm{pred}}=16$ with hidden width $H=4096$,
the reference is refined $N_{\mathrm{ref}}=1$ time, and the raw token-weight
bounds are $\lambda_{\min}=0.8$ and $\lambda_{\max}=1.2$ before normalisation.
The shrinkage is $\eta=0.1$, the relative variance floor is
$r_{\min}=10^{-3}$, the response scale floor is $\epsilon_\sigma=10^{-6}$,
and the margin temperature floor is $\epsilon_\tau=10^{-8}$.
The advantage-normalisation stabiliser is $\epsilon_A=10^{-6}$, and
the diagonal metric uses the ridge term $\epsilon_D=10^{-8}$.
The lower and upper clipping offsets are $\epsilon_l=3\times10^{-4}$ and
$\epsilon_h=4\times10^{-4}$, respectively; the importance ratio is clipped to
$[1-\epsilon_l,1+\epsilon_h]=[0.9997,1.0004]$.
Auxiliary KL and entropy losses are disabled.

\begin{table}[!htbp]
    \centering
    \caption{RL training configuration. The global actor mini-batch of $512$
        responses corresponds to $64$ prompts per optimisation step.}
    \label{tab:rl_training_configuration}
    \small
    \begin{tabular}{ll}
        \toprule
        Setting & RL \\
        \midrule
        Responses per input
            & $G=8$ \\
        Prompts per optimisation step
            & $64$ \\
        Global actor mini-batch
            & $B=512$ responses \\
        Forward micro-batch per GPU
            & $1$ response \\
                  Optimisation steps
          & $50$ \\
      Total prompt draws
          & $3{,}200$ \\
      Total sampled responses
          & $25{,}600$ \\
        \midrule
        Predictive layer and hidden width
            & $L_{\mathrm{pred}}=16$, $H=4096$ \\
        Reference refinements
            & $N_{\mathrm{ref}}=1$ \\
        Raw token-weight bounds
            & $\lambda_{\min}=0.8$, $\lambda_{\max}=1.2$ \\
        Shrinkage and relative variance floor
            & $\eta=0.1$, $r_{\min}=10^{-3}$ \\
        Response scale floor
            & $\epsilon_\sigma=10^{-6}$ \\
        Margin temperature floor
            & $\epsilon_\tau=10^{-8}$ \\
        Advantage-normalisation stabiliser
            & $\epsilon_A=10^{-6}$ \\
        Diagonal metric ridge term
            & $\epsilon_D=10^{-8}$ \\
        Lower and upper clipping offsets
            & $\epsilon_l=3\times10^{-4}$, $\epsilon_h=4\times10^{-4}$ \\
        Importance-ratio clipping interval
            & $[0.9997,1.0004]$ \\
        Auxiliary KL and entropy losses
            & Disabled \\
        \bottomrule
    \end{tabular}
\end{table}

\clearpage

\begin{table*}[p]
\centering
\caption{Source collections for the original SFT candidate pool.
Counts reflect raw source-level records (in millions, M) prior to cross-source
deduplication and joint data selection; the total is rounded to two decimal
places.}
\label{tab:sft_source_inventory}
\footnotesize
\setlength{\tabcolsep}{3pt}
\renewcommand{\arraystretch}{1.18}
\begin{tabular*}{\textwidth}{@{\extracolsep{\fill}}p{0.245\textwidth}p{0.31\textwidth}p{0.24\textwidth}r@{}}
\hline
\textbf{Source and reference} & \textbf{Release or dataset ID} &
\textbf{Supervision} & \textbf{Records (M)} \\
\hline
Innovator-VL-Instruct-46M~\citep{wen2026innovator} & \path{InnovatorLab/Innovator-VL-Instruct-46M} & General, reasoning, and science & 46.000 \\
LLaVA-OneVision-1.5-Instruct~\citep{srcLLaVA2025} & \path{mvp-lab/LLaVA-OneVision-1.5-Instruct-Data} & General visual instructions & 25.000 \\
Honey-Data-15M~\citep{srcHoney2026} & \path{Open-Bee/Honey-Data-15M} & Multimodal reasoning & 15.000 \\
LLaVA-NeXT-780K~\citep{srcNext780K2025} & \path{mvp-lab/LLaVA-NeXT-780k-webdataset} & Visual instruction following & 0.780 \\
Llamole-MolQA~\citep{srcMolQA2024} & \path{liuganghuggingface/Llamole-MolQA} & Molecular design & 0.128 \\
MolParser-7M~\citep{srcMolParser2025} & \path{UniParser/MolParser-7M} & Molecular structure recognition & 7.000 \\
Molecular and reaction instructions~\citep{wen2026innovator} & Innovator-VL scientific instruction collection & Molecular structures and reactions & 0.0072 \\
OmniScience~\citep{srcOmniScience2026} & \path{UniParser/OmniScience} & Scientific figure understanding & 1.500 \\
OmniScience additional subset~\citep{srcOmniScience2026} & \path{UniParser/OmniScience} & Scientific figure understanding & 0.030 \\
SFE-train~\citep{srcSFETrain2025} & \path{InternScience/SFE-train} & Scientific question answering & 0.170 \\
HoliSpatial-QA-2M~\citep{srcHoliSpatial2026} & \path{Holi-Spatial/HoliSpatial-QA-2M} & 3D spatial question answering & 2.000 \\
LLaVA-OneVision-2-Spatial~\citep{srcOVTwo2026} & LLaVA-OneVision-2 spatial release & Spatial understanding & 4.000 \\
VisionFoundry-10K~\citep{srcVisionFoundry2026} & \path{zlab-princeton/VisionFoundry-10K} & Visual perception and spatial tasks & 0.010 \\
Anomaly-Instruct-125K~\citep{srcAnomaly2025} & Anomaly-OneVision / 125K release & Anomaly detection and reasoning & 0.125 \\
DDQA~\citep{srcDDQA2025} & EIAD / DDQA release & Defect question answering & 0.280 \\
MMR-AD~\citep{srcMMRAD2026} & \path{xcyao00/MMR-AD} & Industrial anomaly reasoning & 0.127 \\
DeepVision-103K~\citep{srcDeepVision2026} & \path{skylenage-ai/DeepVision-103K} & Visual mathematical reasoning & 0.103 \\
\hline
\textbf{Total} & & & \textbf{102.26} \\
\hline
\end{tabular*}
\par\smallskip
\begin{minipage}{\textwidth}
\footnotesize
Innovator-VL-Instruct-46M integrates general, reasoning, and scientific
data, including LLaVA-OneVision-1.5-Instruct and Honey-Data-15M.
Source membership is retained during joint selection.
The two OmniScience rows record the main collection and its additional
30K subset under the same public dataset release.
\end{minipage}
\end{table*}
\clearpage

\section{Evaluation Details}
\label{app:evaluation_details}

\subsection{Benchmark Details}
\label{app:benchmark_details}

The evaluation suite comprises 22 benchmarks across general
multimodal understanding (12), scientific understanding (8), and spatial
understanding (2).
Table~\ref{tab:benchmark-evaluation-settings} summarises splits, metrics,
decoding settings, and grading procedures.

\paragraph{General multimodal understanding.} We assess diagrams, charts,
documents, text, and real-world scenes.

\begin{itemize}
  \item \textbf{AI2D}~\citep{kembhavi2016ai2d} tests question answering on diagrams; we
present test-set accuracy.

  \item \textbf{ChartQA}~\citep{masry2022chartqa} evaluates visual and numerical
reasoning over charts. We use the test split and report relaxed accuracy,
allowing a $5\%$ relative error tolerance for numerical answers.

  \item \textbf{InfographicVQA}~\citep{mathew2022infographicvqa}, abbreviated as InfoVQA
in our configuration table, evaluates question answering over infographics. We
use the validation partition and report Average Normalised Levenshtein
Similarity (ANLS), with a normalised edit-distance threshold of $0.5$.

  \item \textbf{DocVQA}~\citep{mathew2021docvqa}
  evaluates question answering over document images.
  We use the validation split and report ANLS with the same
  edit-distance threshold as InfographicVQA.

  \item \textbf{MMBench (EN dev)}~\citep{liu2024mmbench}: multimodal perception and reasoning;
English development accuracy.

  \item \textbf{MME-RealWorld (EN)}~\citep{zhang2025mmerealworld}
  evaluates visual understanding in realistic scenes.
  We use the evaluation partition named \texttt{train} in the
  dataset-loader configuration and report accuracy.

  \item \textbf{MMStar}~\citep{chen2024mmstar} assesses multimodal understanding across
capability categories. Our reported metric is macro accuracy on \texttt{val},
averaging accuracy across all level-2 categories.

  \item \textbf{OCRBench}~\citep{liu2024ocrbench}: visual text understanding; test score
rescaled from 1,000 points to 0--100.

  \item \textbf{RealWorldQA}~\citep{xai2024realworldqa} assesses real-world visual
question answering; test exact-match accuracy.

  \item \textbf{SEED-Bench-2-Plus}~\citep{li2024seedbench2plus} assesses text-rich
visual comprehension; test-set overall accuracy.

  \item \textbf{V$^{\ast}$Bench}~\citep{wu2024vstar} assesses fine visual details in
images; test-set overall accuracy.

  \item \textbf{SimpleVQA}~\citep{cheng2025simplevqa} assesses factual visual question
answering; test judged accuracy.
\end{itemize}

\paragraph{Scientific understanding.} We assess scientific visuals, molecules,
reactions, proteins, and scientific questions.

\begin{itemize}
  \item \textbf{EMVista}~\citep{wen2026innovator} assesses electron-microscopy
understanding; test exact-match accuracy.

  \item \textbf{ScienceQA}~\citep{lu2022scienceqa} tests multimodal science question
answering; we present test-set accuracy.

  \item \textbf{MolParse}~\citep{wen2026innovator}: molecular image understanding and
structure parsing; test judged accuracy.

  \item \textbf{OpenRxn}~\citep{wen2026innovator} tests chemical reaction comprehension;
we present test-set judged accuracy.

  \item \textbf{RxnBench (EN)}~\citep{li2025rxnbench} evaluates chemical reaction
understanding grounded in scientific literature. We use the English partition,
identified as \texttt{en} in the dataset configuration, and report the accuracy.

  \item \textbf{SmolInstruct-v2}~\citep{yu2024llasmol} is the SMolInstruct variant used in our pipeline. We assess the partition named \texttt{train} and
report the unweighted mean over 14 tasks. Metrics include Morgan fingerprint
similarity, ROUGE-1, formula and name matching, Boolean accuracy, and
$\exp(-\mathrm{RMSE})$ for ESOL and Lipo regression.
Table~\ref{tab:benchmark-evaluation-settings} gives generation limits by
subtask.

  \item \textbf{ProteinLMBench}~\citep{shen2024proteinlmbench}: protein understanding;
accuracy on evaluation partition \texttt{train}.

  \item \textbf{SFE (EN)}~\citep{zhou2025sfe} is the English evaluation variant of
Scientists' First Exam. We evaluate the test split and report a composite score
combining normalised judge scores for multiple-choice and exact-answer items,
ROUGE-L for open-ended items, and intersection over union for bounding-box
items. This composite is reported under the aggregation field
\texttt{exact\_match}.
\end{itemize}

\paragraph{Spatial understanding.} These benchmarks assess spatial reasoning and
embodied understanding.

\begin{itemize}
  \item \textbf{EmbSpatial-Bench}~\citep{du2024embspatial}, abbreviated as EmbSpatial in
the configuration table, evaluates spatial relationships in embodied scenes. We
use the designated test split and report accuracy.

  \item \textbf{ERQA}~\citep{geminiroboticsteam2025erqa} assesses real-world embodied
understanding; test accuracy.
\end{itemize}

\begin{table*}[t]
\centering
\begin{threeparttable}
\caption{Benchmark-specific evaluation settings and metrics.}
\label{tab:benchmark-evaluation-settings}

\footnotesize
\setlength{\tabcolsep}{2pt}
\renewcommand{\arraystretch}{1.15}

\begin{tabular*}{\textwidth}{@{\extracolsep{\fill}}lllccccccc@{}}
\toprule
Benchmark &
Split &
Metric &
\shortstack{Max new\\tokens} &
Temp. &
Top-$p$ &
Top-$k$ &
\shortstack{Few-shot\\examples} &
\shortstack{Samples\\per item} &
Grading \\
\midrule

\multicolumn{10}{l}{\textit{General}} \\
AI2D
& test & Accuracy
& 16 & 0 & -- & -- & 0 & 1 & R \\

ChartQA
& test & Relaxed accuracy
& 16 & 0 & -- & -- & 0 & 1 & R \\

InfoVQA
& validation & ANLS
& 32 & 0 & -- & -- & 0 & 1 & R \\

DocVQA
& validation & ANLS
& 32 & 0 & -- & -- & 0 & 1 & R+F \\

MMBench (EN dev)
& dev & Accuracy
& 1024 & 0 & 1.0 & -- & 0 & 1 & J \\

MME-RealWorld (EN)
& train & Accuracy
& 16 & 0 & 1.0 & -- & 0 & 1 & R+F \\

MMStar
& val & Macro accuracy
& 1024\tnote{a} & 0\tnote{a} & -- & -- & 0 & 1 & R+F \\

OCRBench
& test & Normalised score
& 128 & 0 & 1.0 & -- & 0 & 1 & J \\

RealWorldQA
& test & Exact match
& 16 & 0 & 1.0 & -- & 0 & 1 & R \\

SEED-Bench-2-Plus
& test & Overall accuracy
& 16 & 0\tnote{a} & -- & -- & 0 & 1 & R+F \\

V$^\ast$Bench
& test & Overall accuracy
& 16 & 0 & 1.0 & -- & 0 & 1 & R \\

SimpleVQA
& test & Judged accuracy
& 32 & 0 & 1.0 & -- & 0 & 1 & J \\

\midrule
\multicolumn{10}{l}{\textit{Science}} \\

EMVista
& test & Exact-match accuracy
& 256 & 0 & 1.0 & -- & 0 & 1 & R \\

ScienceQA
& test & Accuracy
& 16 & 0 & -- & -- & 0 & 1 & R+F \\

MolParse
& test & Judged accuracy
& 256 & 0 & 1.0 & -- & 0 & 1 & J \\

OpenRxn
& test & Judged accuracy
& 256 & 0 & 1.0 & -- & 0 & 1 & J \\

RxnBench (EN)
& en & Accuracy
& 16 & 0 & 1.0 & -- & 0 & 1 & R+F \\

SmolInstruct-v2
& train & 14-task mean\tnote{b}
& 20--1024\tnote{b} & 0 & -- & -- & 0 & 1 & R+F \\

ProteinLMBench
& train & Accuracy
& 32 & 0 & -- & -- & 0 & 1 & R+F \\

SFE (EN)
& test & Composite score\tnote{c}
& 1024 & 0\tnote{a} & -- & -- & 0 & 1 & R+J \\

\midrule
\multicolumn{10}{l}{\textit{Spatial}} \\

EmbSpatial
& test & Accuracy
& 1024 & 0\tnote{a} & -- & -- & 0 & 1 & R \\

ERQA
& test & Accuracy
& 1024 & 0\tnote{a} & -- & -- & 0 & 1 & R \\

\bottomrule
\end{tabular*}

\begin{tablenotes}[flushleft]
\footnotesize

\item[]
\textbf{Notation.}
``--'' indicates an unspecified value.

\item[a]
Default value.

\item[]
\textbf{Grading.}
R: native/rule-based scoring.
F: answer-extraction fallback followed by native scoring.
J: benchmark-specific judging, reusing native scores when available.
Qwen3.5-9B supplies model-based grading for MolParse and OpenRxn and
fallback extraction or grading for tasks with native scoring.

\item[]
\textbf{Metric details.}
ChartQA uses 5\% relative tolerance for numerical answers.
ANLS uses a normalised edit-distance threshold of 0.5.
MMStar averages accuracy across its level-2 categories.
OCRBench is normalised from its 1000-point score.
Scores in Table~\ref{tab:evaluation_detailed} are reported on a 0--100 scale.

\item[b]
SmolInstruct-v2 reports the unweighted mean of 14 task scores.
Output limits are:
20 tokens for i2f/s2f name conversion and the four Boolean
property-prediction tasks;
128 for forward synthesis;
960 for retrosynthesis;
1024 for the remaining tasks.
Metrics include Morgan fingerprint similarity, ROUGE-1,
formula/name matching, Boolean accuracy, and
$\exp(-\mathrm{RMSE})$ for ESOL/Lipo regression.

\item[c]
The reported SFE (EN) field is named \texttt{exact\_match} in the
aggregation output, but it is a composite:
normalised judge scores for MCQ/exact-answer items,
ROUGE-L for open-ended items, and IoU for bounding-box items.

\end{tablenotes}
\end{threeparttable}
\end{table*}

\FloatBarrier
\subsection{Evaluation Settings}
\label{app:evaluation_protocol}

\paragraph{Evaluation framework.} We evaluate models using
\texttt{lmms-eval}~\citep{zhang2025lmmseval} with vLLM~\citep{kwon2023vllm}
on NVIDIA A100 GPUs.

\begin{figure*}[t]
  \centering
  \includegraphics[width=\textwidth]{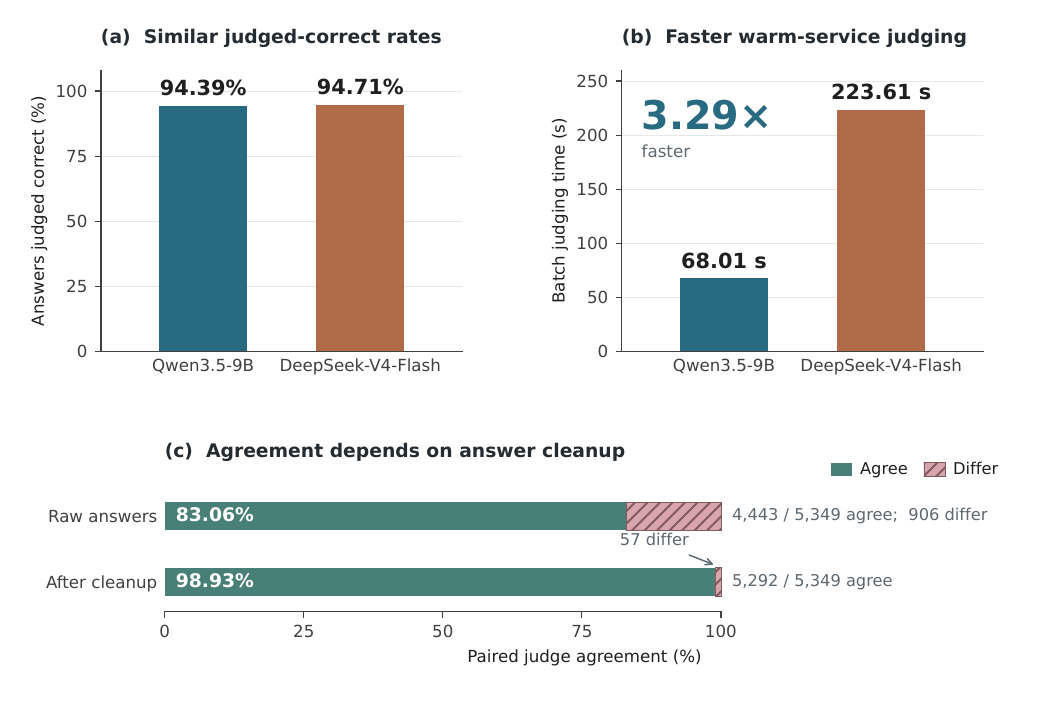}
  \caption{Comparison of Qwen3.5-9B and DeepSeek-V4-Flash for answer
  extraction and grading.
  (a) Fractions of responses judged correct.
  (b) Batch judging time with services already warmed up.
  (c) Agreement across 5,349 paired judgments before and after
  answer cleanup.
  Hatched segments indicate disagreements.}
  \label{fig:judge_comparison}
\end{figure*}

\paragraph{Answer extraction and grading.}
We use benchmark-specific native scoring and model-based grading.
MolParse and OpenRxn use Qwen3.5-9B to compare each response with the
reference answer under chemistry-specific criteria: structural equivalence,
numerical agreement, semantic equivalence, and Yes/No consistency.
For tasks with native scoring, the evaluation harness supports answer
extraction and grading fallbacks, including low or zero native scores.
To assess this choice, we compare Qwen3.5-9B with DeepSeek-V4-Flash
in a dedicated experiment (Figure~\ref{fig:judge_comparison}).
The two models judge $94.39\%$ and $94.71\%$ of responses correct,
respectively, a difference of $0.32$ percentage points.
Across 5,349 paired judgments, agreement rises from $83.06\%$
(4,443/5,349) on raw answers to $98.93\%$ (5,292/5,349) after answer
cleanup, reducing disagreements from 906 to 57.

With the services already warmed up, Qwen3.5-9B completes batch
judging in 68.01\,s, compared with 223.61\,s for DeepSeek-V4-Flash,
yielding a $3.29\times$ speedup.

\FloatBarrier
\subsection{Prompt Details}
\label{app:prompt_details}
\paragraph{Task-specific prompts.}
We use the default evaluation prompts defined by the corresponding
task implementations in the \texttt{lmms-eval} pipeline.
Prompt construction follows each task's input fields, question
format, and answer requirements.

\paragraph{Answer formats.} We retain the answer-format requirements specified
by each task. For multiple-choice questions, these requirements determine how
the available options are presented and how the selected option is expressed.
For short-answer questions, the expected response is evaluated using the task's
matching or similarity metric. Tasks with structured outputs retain their
corresponding output representations and task-specific parsing rules. The prompt
instructions, answer extraction, and scoring procedure therefore remain aligned.

\paragraph{Evaluation and judge prompts.}
Task prompts obtain responses from the evaluated model. Judge prompts
compare responses with reference answers under benchmark-specific
criteria, either for model-graded tasks or during scoring fallback.

We present evaluation prompts by benchmark category. Braced fields
are replaced with the corresponding sample-specific content. Image markers
indicate visual inputs and need not be literal formatter text. The number of
options follows each example. The templates show the user prompts.
Bold type in the displayed prompts represents Markdown emphasis in the original inputs.

\subsubsection{General Multimodal Understanding}

\begin{EvalPrompt}{AI2D}
\texttt{\textless{}image\textgreater{}}\par
\{question\}\par
A. \{choice\_1\}\par
B. \{choice\_2\}\par
C. \{choice\_3\}\par
D. \{choice\_4\}\par
Answer with the option's letter from the given choices directly.
\end{EvalPrompt}

\begin{EvalPrompt}{ChartQA}
\texttt{\textless{}image\textgreater{}}\par
\{question\}\par
Answer the question with a single word.
\end{EvalPrompt}

\begin{EvalPrompt}{InfoVQA (val)}
\texttt{\textless{}image\textgreater{}}\par
\{question\}\par
Answer the question using a single word or phrase.
\end{EvalPrompt}

\begin{EvalPrompt}{DocVQA (val)}
\texttt{\textless{}image\textgreater{}}\par
\{question\}\par
Answer the question using a single word or phrase.
\end{EvalPrompt}

\begin{EvalPrompt}{MMBench (EN)}
\texttt{\textless{}image\textgreater{}}\par
\{hint\} \{question\} There are several options:\par
A. \{choice\_A\}\par
B. \{choice\_B\}\par
C. \{choice\_C\}\par
D. \{choice\_D\}\par
\smallskip
Answer with the option's letter from the given choices directly.
\end{EvalPrompt}

\begin{EvalPrompt}{MME-RealWorld (EN)}
\texttt{\textless{}image\textgreater{}}\par
\{question\} The choices are listed below:\par
\{options\}\par
Select the best answer to the above multiple-choice question based on
the image. Respond with only the letter (A, B, C, D, or E) of the
correct option.\par
The best answer is:
\end{EvalPrompt}

\begin{EvalPrompt}{MMStar}
\texttt{\textless{}image\textgreater{}}\par
\{question\}\par
Answer with the option's letter from the given choices directly
\end{EvalPrompt}

\begin{EvalPrompt}{OCRBench}
\texttt{\textless{}image\textgreater{}}\par
\{question\}
\end{EvalPrompt}

\begin{EvalPrompt}{RealWorldQA}
\texttt{\textless{}image\textgreater{}}\par
\{question\}
\end{EvalPrompt}

\begin{EvalPrompt}{SEED-Bench-2-Plus}
\texttt{\textless{}image\textgreater{}}\par
\{question\}\par
A. \{choice\_A\}\par
B. \{choice\_B\}\par
C. \{choice\_C\}\par
D. \{choice\_D\}\par
Answer with the option's letter from the given choices directly.
\end{EvalPrompt}

\begin{EvalPrompt}{V$^{\ast}$Bench}
\texttt{\textless{}image\textgreater{}}\par
\{question\}\par
A. \{choice\_1\}\par
B. \{choice\_2\}\par
C. \{choice\_3\}\par
D. \{choice\_4\}\par
Answer with the option's letter from the given choices directly.
\end{EvalPrompt}

\begin{EvalPrompt}{SimpleVQA}
\texttt{\textless{}image\textgreater{}}\par
\{question\}\par
Answer the question using a short phrase.
\end{EvalPrompt}

\subsubsection{Scientific Understanding}

\begin{EvalPrompt}{EMVista}
\texttt{\textless{}image\textgreater{}}\par
\{problem\}\par
Answer with the option's letter from the given choices directly.
\end{EvalPrompt}

\begin{EvalPrompt}{ScienceQA}
\texttt{\textless{}image, if present\textgreater{}}\par
Context: \{hint\}\par
\{question\}\par
A. \{choice\_1\}\par
B. \{choice\_2\}\par
C. \{choice\_3\}\par
D. \{choice\_4\}\par
Answer with the option's letter from the given choices directly.
\end{EvalPrompt}

\begin{EvalPrompt}{MolParse}
\texttt{\textless{}image(s), if present\textgreater{}}\par
\{question\}
\end{EvalPrompt}

\begin{EvalPrompt}{OpenRxn}
\texttt{\textless{}image, if present\textgreater{}}\par
\{question\}
\end{EvalPrompt}

\begin{EvalPrompt}{RxnBench (EN)}
\texttt{\textless{}image\textgreater{}}\par
Question: \{question\}\par
Choices:\par
A. \{choice\_1\}\par
B. \{choice\_2\}\par
C. \{choice\_3\}\par
D. \{choice\_4\}\par
Based on the image and the question, choose the most appropriate
answer.\par
\textbf{Only output a single letter (A, B, C, or D)}.
Do NOT output any other text or explanation.
\end{EvalPrompt}

\paragraph{SmolInstruct-v2.} Each of the templates covers one of the 14 subtasks
and precedes its task-specific input.

\begin{EvalPrompt}{SmolInstruct-v2 / Forward synthesis}
Predict the major product(s) for these reactants.
Output the product(s) in SMILES format.\par
\smallskip
\{input\}
\end{EvalPrompt}

\begin{EvalPrompt}{SmolInstruct-v2 / Retrosynthesis}
Suggest the starting materials (reactants) for the given product.
If multiple reactants are needed, separate them with a period (.).
Output only the SMILES strings.\par
\smallskip
\{input\}
\end{EvalPrompt}

\begin{EvalPrompt}{SmolInstruct-v2 / Molecule captioning}
Describe the following molecule's structure and chemical
classification in detail:\par
\smallskip
\{input\}
\end{EvalPrompt}

\begin{EvalPrompt}{SmolInstruct-v2 / Molecule generation}
Generate the SMILES string for a molecule that fits this description:\par
\smallskip
\{input\}
\end{EvalPrompt}

\begin{EvalPrompt}{SmolInstruct-v2 / IUPAC name to molecular formula}
Determine the molecular formula of this IUPAC name.
Output only the molecular formula, without any explanation or
extra text.\par
\smallskip
\{input\}
\end{EvalPrompt}

\begin{EvalPrompt}{SmolInstruct-v2 / IUPAC name to SMILES}
Convert this IUPAC name to its SMILES structure.
Output only the SMILES string, without any explanation or extra text.\par
\smallskip
\{input\}
\end{EvalPrompt}

\begin{EvalPrompt}{SmolInstruct-v2 / SMILES to molecular formula}
Determine the molecular formula of this SMILES string.
Output only the molecular formula, without any explanation or
extra text.\par
\smallskip
\{input\}
\end{EvalPrompt}

\begin{EvalPrompt}{SmolInstruct-v2 / SMILES to IUPAC name}
Convert this SMILES structure to its IUPAC name.
Output only the IUPAC name, without any explanation or extra text.\par
\smallskip
\{input\}
\end{EvalPrompt}

\begin{EvalPrompt}{SmolInstruct-v2 / ESOL}
As a specialized chemist, calculate the logSol (aqueous solubility)
for the molecule below. Consider the molecular weight, number of
rotatable bonds, and aromatic proportion. Provide the final logSol
value as a floating point number. Output: [value]\par
\smallskip
\{input\}
\end{EvalPrompt}

\begin{EvalPrompt}{SmolInstruct-v2 / Lipophilicity}
Analyze the lipophilicity (logP) of this molecular structure.
Focus on the hydrophobic and hydrophilic balance.
Provide the numerical logP value only. Output: [value]\par
\smallskip
\{input\}
\end{EvalPrompt}

\begin{EvalPrompt}{SmolInstruct-v2 / BBBP}
Does this molecule penetrate the Blood-Brain Barrier (BBBP)?
Answer strictly with 'Yes' or 'No'.\par
\smallskip
\{input\}
\end{EvalPrompt}

\begin{EvalPrompt}{SmolInstruct-v2 / ClinTox}
Predict the clinical toxicity of this molecule.
Answer strictly with 'Yes' or 'No'.\par
\smallskip
\{input\}
\end{EvalPrompt}

\begin{EvalPrompt}{SmolInstruct-v2 / HIV}
Analyze the SMILES string and predict its HIV activity.
Answer strictly with 'Yes' or 'No'.\par
\smallskip
\{input\}
\end{EvalPrompt}

\begin{EvalPrompt}{SmolInstruct-v2 / SIDER}
Does this drug cause the specific side effect?
Answer strictly with 'Yes' or 'No'.\par
\smallskip
\{input\}
\end{EvalPrompt}

\Needspace{17\baselineskip}
\begin{EvalPrompt}{ProteinLMBench}
Answer the multiple-choice question based solely on the provided
context.\par
If you are still unsure about the answer, output option 7.\par
Select only ONE correct option by its number.
Start your response with 'The correct option is' followed by the
option number ONLY. eg: "The correct option is Option X."\par
\smallskip
Question:\par
\{question\}\par
Options:\par
\{options\}\par
\smallskip
The correct option is:
\end{EvalPrompt}

\paragraph{SFE (EN).} The templates below cover multiple-choice, exact-match,
and open-ended questions. Bounding-box localisation uses the open-ended
template, with responses scored by intersection over union.

\begin{EvalPrompt}{SFE (EN) / Multiple choice}
\texttt{\textless{}image(s)\textgreater{}}\par
You are an expert in \{field\} and need to solve the following
question.\par
The question is a multiple-choice question.
Answer with the option letter from the given choices.\par
\smallskip
\{question\}\par
\{options\}
\end{EvalPrompt}

\begin{EvalPrompt}{SFE (EN) / Exact match}
\texttt{\textless{}image(s)\textgreater{}}\par
You are an expert in \{field\} and need to solve the following
question.\par
The question is an exact match question.
Answer the question using a single word or phrase.\par
\smallskip
\{question\}
\end{EvalPrompt}

\begin{EvalPrompt}{SFE (EN) / Open ended}
\texttt{\textless{}image(s)\textgreater{}}\par
You are an expert in \{field\} and need to solve the following
question.\par
The question is an open-ended question.
Answer the question using a phrase.\par
\smallskip
\{question\}
\end{EvalPrompt}

\subsubsection{Spatial Understanding}

\begin{EvalPrompt}{EmbSpatial}
\texttt{\textless{}image\textgreater{}}\par
Note: You only need to respond with A, B, C, D without providing
any additional information.\par
\{question\}\par
A) \{choice\_1\}\par
B) \{choice\_2\}\par
C) \{choice\_3\}\par
D) \{choice\_4\}
\end{EvalPrompt}

\begin{EvalPrompt}{ERQA}
\texttt{\textless{}image(s)\textgreater{}}\par
\{question\}
\end{EvalPrompt}

\end{document}